\documentclass[11pt]{article}
\usepackage[T1]{fontenc}
\usepackage[utf8]{inputenc}
\usepackage{amsmath,amsthm}
\usepackage{newtxtext,newtxmath}
\usepackage[a4paper,margin=2.5cm]{geometry}
\usepackage{microtype}
\usepackage{graphicx}
\usepackage{xcolor}
\usepackage{booktabs,multirow,array}
\usepackage{algorithm,algorithmic}
\usepackage[numbers,sort&compress]{natbib}
\usepackage[font=small,labelfont=bf]{caption}
\usepackage{enumitem}
\usepackage{fancyhdr}
\usepackage{titlesec}
\usepackage[colorlinks=true,linkcolor=blue!50!black,citecolor=blue!50!black,urlcolor=blue!50!black]{hyperref}
\usepackage{xurl}
\usepackage[section]{placeins}
\usepackage{pgfplots}
\pgfplotsset{compat=1.18}
\usepgfplotslibrary{groupplots}

\newtheorem{proposition}{Proposition}
\newcommand{\ttone}[1]{\textsc{#1}}
\newcommand{\TER}{\mathrm{TER}}

\titleformat{\section}{\large\bfseries}{\thesection}{0.8em}{}
\titleformat{\subsection}{\normalsize\bfseries}{\thesubsection}{0.8em}{}
\title{\Large\bfseries ToNiC: Tone-Noise Correction With Annotation Channels Estimated\\
From Repeated Transcriptions for Fongbe Speech Recognition}
\author{Mika\"el A. Mousse\\[0.3em]
\small Institut Universitaire de Technologie, Universit\'e de Parakou, Parakou, Benin\\
\small\texttt{mikael.mousse@univ-parakou.bj}}
\date{}

\begin{document}
\maketitle
\thispagestyle{fancy}

\begin{abstract}
\noindent
Fongbe marks lexical and grammatical tone with diacritics, yet the transcriptions used to train speech recognisers omit many of them: two transcriptions of the same recording disagree on about 4\% of tones, mostly because a high tone was left unwritten. We propose ToNiC (Tone-Noise Correction), a forward loss correction applied to the tonal tier of a CTC recogniser, whose noise channel is estimated before training from repeated transcriptions with a directional estimator and kept fixed, without clean labels or the true noise rate. On JML-fon-speech-v1 (speaker-disjoint splits, 40 fine-tuning runs of three self-supervised encoders, paired speaker-level bootstrap), we combine the released labels with controlled omissions of 10--30\% of high tones. Before any training, the estimator recovers the omission rate within 10\%. At 30\% omission, ToNiC lowers the tone error rate by 1.68 and 0.66 points in two noise realisations, restores the share of high tones written from 84--89\% to 98\%, and comes within 0.25 points of the true channel; revised during training, it matches or exceeds the true channel ($-1.95$ and $-1.06$ points). A rate wrong by a factor of two still keeps 75\% of the gain of the true channel. A channel learned jointly with the model under the usual least-noise penalty collapses to the identity, which we explain by non-identifiability; symmetric estimates, label smoothing and generalised cross-entropy leave the under-marking in place. On the released labels, whose noise is about 2\%, no correction is needed, and the high-tone ratio of a baseline signals when it is. Code, run logs and a tone-aware XLS-R recogniser are publicly released.
\end{abstract}


\section{Introduction}\label{sec:intro}
Tone carries lexical and grammatical contrasts in most languages of sub-Saharan Africa. In Fongbe (Fon), a Gbe language spoken mainly in Benin, the orthography marks tone with vowel diacritics, so a recogniser that drops or misplaces them produces text that a reader must disambiguate by hand. Self-supervised encoders now make speech recognition feasible for such languages from a few tens of hours of transcribed speech~\cite{baevski2020wav2vec,babu2022xlsr,pratap2024mms,zanonboito2024mhubert}, and the recent release of a corpus of more than 250 hours~\cite{laleye2026jml,jml2026dataset} has moved Fongbe from the very-low-resource regime into one where the transcriptions, rather than the amount of audio, limit what a model can learn. Fongbe nevertheless remains a low-resource language: it has millions of speakers but little transcribed speech beyond this corpus, few annotators trained in its tonal orthography, and no clean tone-marked reference against which transcriptions could be checked. Tone marks are the weak point of those transcriptions. Before review, a quarter of the word forms of the corpus appeared with more than one tonal spelling~\cite{laleye2026jml}, and, as we show, two transcriptions of the same recorded text still disagree on about 4\% of tones, mostly because one of them leaves a high tone unwritten.

This matters twice. Tone marks are the target that the model learns to write, so systematic omissions teach it to under-mark high tones; and they are the reference that it is scored against, so the same omissions blur evaluation. Machine learning has a textbook answer to the first problem. Forward loss correction passes the model's clean posterior through a noise-transition matrix $T$ during training, so that the model explains the \emph{written} labels through a noisy channel and keeps its own predictions clean~\cite{patrini2017making}. Tone is an unusually good fit for this machinery: in a connectionist temporal classification (CTC) model~\cite{graves2006ctc} the segmental layer is reliable and only the tone of each vowel is in doubt, so the channel is a small $5\times5$ matrix acting on one tier. What the answer leaves open is where $T$ comes from. Learning it jointly with the model is the standard choice when it is unknown~\cite{sukhbaatar2015training,goldberger2017training,tanno2019learning}.

This article studies forward tone-noise correction for a fully fine-tuned self-supervised recogniser and asks, concretely, how to obtain a channel that helps. We call the resulting approach ToNiC (Tone-Noise Correction): a forward correction restricted to the tonal tier of a CTC model, whose channel is fixed before training from repeated transcriptions of the same texts rather than learned with the model. We work on JML-fon-speech-v1 with speaker-disjoint splits, and we combine its real labels with controlled omissions of high tones, where the true channel is known by construction. The synthetic noise is a measuring device, not a substitute for real data. A correction method can only be judged against the channel it is meant to undo, and no clean tone reference exists for Fongbe; the released labels, moreover, have been reviewed and carry only mild noise, so on their own they cannot tell a method that removes strong omission noise from one that does nothing. We therefore inject the error that the repeated transcriptions of the corpus show to dominate, the omission of high tones, with speaker-dependent rates, at levels that stand for transcriptions that have not been reviewed for tone, and we keep the development and test labels untouched. Our findings are:

\begin{enumerate}
\item \textbf{A channel estimated from repeated transcriptions recovers most of the benefit of the true channel.} At 30\% omission, ToNiC lowers the tone error rate by 1.68 and 0.66 points in two noise realisations (paired 95\% intervals excluding zero), restores the marking of high tones from 84--89\% to 98\%, and is within 0.25 points of the oracle, then statistically indistinguishable from it. It needs neither clean labels nor the true noise rate, and a channel whose rate is wrong by a factor of two keeps most of the gain. Used as the starting point of a channel revised during training, the estimate reaches the oracle in both seeds, whereas generalised cross-entropy, a robust loss that ignores the direction of the noise, leaves the under-marking in place.
\item \textbf{A correct channel removes most of the damage of omission noise.} With the true rate, correction lowers the tone error rate from 8.71\% to 7.35\% on average over three seeds, improves every seed, and makes the outcome nearly insensitive to the noise realisation.
\item \textbf{Fixing the channel avoids the failure of jointly learned channels, which we explain.} A channel learned with the model under the usual least-noise penalty shrinks towards the identity from the moment it is released; an invariance argument shows why (Section~\ref{sec:collapse}, Figure~\ref{fig:eps}), and removing the penalty in a family restricted to the form of the noise lets the likelihood recover the rate (27.5\% and 26.0\% for realised rates of 29.8\% and 28.3\%).
\item \textbf{A simple diagnostic says when correction is needed.} The share of high tones written by an uncorrected model is 0.99 on the released labels, whose natural noise ($\approx2\%$) needs no correction, and 0.84--0.89 under strong omission noise, where correction pays.
\end{enumerate}

All experiments use one corpus, public splits checked by hash, and the free GPU quota of a public platform, and all code and notebooks are released. Beyond these findings, the article contributes a tone-tier forward correction whose channel is estimated from repeated transcriptions without clean labels; an explanation of why jointly learned channels collapse, with the trajectory of the learned rate during training; training curves showing that the gain of a correctly oriented channel appears as soon as it is switched on and persists until the last epoch; a controlled protocol with speaker-dependent omissions, paired speaker-level bootstrap intervals and the high-tone ratio as a diagnostic of under-marking; and a released XLS-R recogniser for tone-marked Fongbe together with a public record of every run.

The rest of the article is organised as follows. Section~\ref{sec:related} reviews Fongbe speech recognition, tone in recognition and in text, learning with noisy labels and imperfect transcripts in speech recognition. Section~\ref{sec:data} describes the corpus and measures its tone noise. Section~\ref{sec:method} presents forward correction on the tone tier, the collapse argument, the channels we compare and the estimators. Section~\ref{sec:setup} gives the experimental protocol, Section~\ref{sec:results} the results, and Section~\ref{sec:discussion} discusses when correction pays off.

\section{Related Work}\label{sec:related}

Our work sits at the meeting point of three lines of research that have rarely been brought together: speech recognition for Fongbe and other African tonal languages, the treatment of tone in recognition and in text, and learning from noisy labels, including its sequence-level variants for speech. We review each in turn and close by positioning ToNiC.

\subsection{Speech Recognition for Fongbe and Related Languages}
Fongbe recognition started with GMM/HMM systems trained on read speech collected for the purpose~\cite{laleye2016first}, and moved to end-to-end models with OkwuGb\'e~\cite{dossou2021okwugbe}. Fine-tuning MMS-300M on 12.3 curated hours reaches 9.48\% WER on the ALFFA test set~\cite{adjovi2026speech}. Speech translation corpora pair Fongbe audio with French text~\cite{kponou2024ffstc}. The JML corpus~\cite{laleye2026jml,jml2026dataset} changed the scale of the problem, with 269 hours from 745 speakers, and has been used to compare CTC output units: after careful Unicode normalisation, characters beat tonal syllables and subwords~\cite{gangbe2026tokenising}. FonBench~\cite{laleye2026fonbench} now ranks 87 configurations of public Fongbe recognisers on a private, speaker-disjoint, tone-aware test set; it reports that training data matter far more than architecture or size, and that systems trained on JML recover about 90\% of tones, against almost none for models trained on corpora with little tone annotation.

These systems all build on multilingual self-supervised encoders. wav2vec~2.0~\cite{baevski2020wav2vec} and its cross-lingual scale-up XLS-R~\cite{babu2022xlsr} established fine-tuning with a CTC head~\cite{graves2006ctc} as the default recipe for languages with little labelled speech; MMS~\cite{pratap2024mms} extended pre-training and fine-tuning to more than a thousand languages, and mHuBERT-147~\cite{zanonboito2024mhubert} showed that a compact model of about 95M parameters trained on 147 languages can compete with much larger ones. Two recent efforts push coverage of African languages further. AfriHuBERT continues the pre-training of mHuBERT-147 on more than 10,000 hours of speech in 1,226 languages~\cite{alabi2025afrihubert}, and Omnilingual ASR scales self-supervised pre-training to 7B parameters and covers more than 1,600 languages~\cite{omnilingual2025}. Larger and broader encoders change how much acoustic evidence for tone a model has; they do not change the supervision it is fine-tuned on. Across this whole line of work the tone marks of the training and reference transcriptions are treated as ground truth, which is the assumption we relax.

\subsection{Tone in Speech Recognition}
Work on tonal languages has mostly asked how to model tone. For Mandarin, end-to-end systems have compared phonemes, syllables and characters as CTC and attention output units~\cite{zou2018comparable}. In language documentation, CTC models for Yongning Na and Eastern Chatino have been used to compare modelling phonemes and tones jointly or separately, with training sets of a few tens of minutes~\cite{adams2018evaluating}. For African languages, tone has been modelled as features fused with self-supervised representations, as in Tupuri~\cite{bayang2026tpuri}, and folded into linguistically informed error measures~\cite{chen2026linguistically}. Our factorisation of each vowel into a segment and a tone follows the orthography of Fongbe and lets the noise model act on the tonal tier alone. Our concern is orthogonal to the modelling question: whatever the units, the tones a model learns come from human transcriptions, and when those transcriptions systematically omit a tone, any model trained on them learns the omission.

\subsection{Tone Marks in Text}
The fragility of written tone is well documented on the text side. For Yor\`ub\'a, another West African tonal language whose orthography marks tone with diacritics, diacritics are mostly absent from electronic text, and automatic diacritic restoration has been cast as sequence-to-sequence translation from undiacritised to diacritised text~\cite{orife2018attentive}. Speech corpora for the same language stress full diacritisation of their transcriptions because the marks carry pronunciation and lexical identity~\cite{gutkin2020yoruba}. Restoration and careful corpus design act before training, on the text itself, and require either a clean diacritised reference or curation effort. We take the complementary route: we leave the transcriptions as they are and model, inside the training loss, the probability that a tone was dropped.

\subsection{Learning With Noisy Labels}
\paragraph{Loss correction and its theory.} With class-conditional noise, unbiased and weighted surrogate losses give performance guarantees for binary classification~\cite{natarajan2013learning}. Forward and backward loss correction extend this to multiclass deep networks and are consistent for per-example losses when the noise-transition matrix is correct and invertible~\cite{patrini2017making}. A survey of deep learning with noisy labels groups the many robust training methods proposed since into a handful of families, among which loss adjustment is one~\cite{song2023survey}. Networks fit the clean majority before memorising noise~\cite{arpit2017closer}, which bounds what any correction can add once the noise is mild. Label smoothing~\cite{szegedy2016rethinking} is the simplest noise-agnostic alternative, and we include it as a baseline. Robust losses such as generalised cross-entropy, which interpolates between cross-entropy and the mean absolute error, bound the influence of labels that the model finds unlikely without modelling the noise~\cite{zhang2018generalized}; we include it as a second noise-agnostic baseline.

\paragraph{Estimating the transition matrix.} The difficulty with loss correction is obtaining the matrix. Early estimators relied on anchor points, examples that belong to a class almost surely~\cite{patrini2017making}; T-Revision removes this requirement by initialising the matrix from near-anchor examples and refining it during training~\cite{xia2019anchor}, and a clusterability condition on learned representations allows the matrix to be recovered from the consensus of noisy labels among neighbouring examples~\cite{zhu2021clusterability}. Confident learning estimates the joint distribution of noisy and true labels from model predictions in order to find and prune label errors~\cite{northcutt2021confident}. Noise adaptation layers learned jointly with the network~\cite{sukhbaatar2015training,goldberger2017training} need extra constraints, such as trace penalties or minimal-noise priors, because many pairs of model and channel explain the same noisy labels equally well; our analysis of the collapse of a jointly learned tone channel (Section~\ref{sec:collapse}) is an instance of this non-identifiability. Gold loss correction sidesteps the problem by estimating the matrix on a small trusted subset with clean labels~\cite{hendrycks2018using}. All of these estimators work from a single label per example together with the model or its features. Ours works from the labels alone, which keeps the channel independent of the network being trained.

\paragraph{Multiple annotators.} Repeated labels of the same item have long been used to estimate annotator error rates without a gold standard, starting with the EM algorithm of Dawid and Skene~\cite{dawid1979maximum}. Raykar et al.\ learn a classifier jointly with the reliability of each annotator~\cite{raykar2010learning}; the crowd layer of Rodrigues and Pereira trains deep networks end to end from the noisy labels of several annotators, with per-annotator confusion matrices on top of the network~\cite{rodrigues2018deep}; and regularised estimation of annotator confusion recovers such matrices for deep models~\cite{tanno2019learning}. Repeated transcriptions of the same prompt play this role in our setting, with a difference that matters for low-resource languages: no transcription is required to be clean, only several independent noisy views of the same content. Unlike most crowdsourcing models, we do not estimate one matrix per annotator but one per corpus and tier, and we fix it before training rather than learning it with the network. Section~\ref{sec:estimation} shows that the form of the estimator matters: a symmetric estimator in the spirit of agreement-based methods assigns a spurious U$\to$H rate, whereas a directional one recovers the H$\to$U rate.

\paragraph{Imperfect transcripts in speech recognition.} Several extensions of CTC relax the assumption that the transcript is exact. W-CTC pads the label with wildcards to handle transcripts that cover only the middle of the audio~\cite{cai2022wctc}. Star temporal classification inserts a star token so that words may be missing at any position, and recovers most of the supervised performance with up to 70\% of labels missing~\cite{pratap2022stc}. Bypass temporal classification encodes the uncertainty of the transcript during training to cope with substitutions and insertions~\cite{gao2023btc}, and omni-temporal classification generalises this to imperfect transcripts with up to 70\% errors~\cite{gao2023otc}. These methods treat errors as unstructured and act on whole tokens, typically words, by adding arcs to the CTC graph. Tone noise in Fongbe is of a different kind: it is structured, one-directional and confined to one tier of each vowel, which is precisely what a transition matrix can express without changing the alignment graph.

\subsection{Positioning}
ToNiC combines three elements that, to our knowledge, have not been put together: forward correction~\cite{patrini2017making} applied inside CTC to one tier of a factorised output, a channel restricted to the confusions that the orthography makes possible, and an estimate of that channel from repeated transcriptions fixed before training. Compared with jointly learned channels~\cite{sukhbaatar2015training,goldberger2017training}, it avoids the collapse that we analyse; compared with trusted-data estimation~\cite{hendrycks2018using}, it needs no clean subset; compared with wildcard extensions of CTC~\cite{cai2022wctc,pratap2022stc,gao2023btc,gao2023otc}, it targets a structured noise that those methods do not model. Compared with text-side diacritic restoration~\cite{orife2018attentive}, it leaves the transcriptions untouched.

\section{Data and Tone Noise}\label{sec:data}

\subsection{Corpus, Units and Splits}
JML-fon-speech-v1~\cite{jml2026dataset} is, to our knowledge, the largest public corpus of transcribed Fongbe speech: 127,574 utterances of 16-kHz read speech, 269.4~hours from 745 speakers, released under CC-BY-4.0~\cite{laleye2026jml}. Transcripts are normalised to Unicode NFD, so that every tone is a combining diacritic on its vowel. We treat each vowel as a tone-bearing unit (TBU) and assign it one of five orthographic classes: high (\ttone{h}, acute accent), low (\ttone{l}, grave), rising (\ttone{r}, caron), falling (\ttone{f}, circumflex) and unmarked (\ttone{u}). The grave accent is almost never written (about 1\% of TBUs), so in practice \ttone{u} stands for every non-high level tone, and the decisive distinction for a reader is whether a high tone is marked.

Table~\ref{tab:splits} lists the splits. They are built once, deterministically, and checked against published SHA-256 sums. Development and test speakers never occur in training, and no tone-less text of the development, test or \emph{agree} sets occurs in training, so neither speaker identity nor sentence memorisation can leak into evaluation. The two training sets are nested (train50 $\subset$ train100) and drawn round-robin over the same 649 speakers, so that a change of size does not change the speaker population. \emph{Agree} gathers 700 texts that were each recorded and transcribed at least twice. Its texts are unseen, but 140 of its 165 speakers also occur in training; it measures agreement-aware tone accuracy, not generalisation to new voices, which is the role of test\_unseen.

\begin{table}[!htbp]
\caption{Splits of JML-fon-speech-v1 used in this study. All splits are disjoint by tone-less text; all but \emph{agree} are also disjoint by speaker.}
\label{tab:splits}
\begin{tabular}{@{}lrrr@{}}
\toprule
Split & Utterances & Hours & Speakers\\
\midrule
train100 & 46,632 & 100.0 & 649\\
train50 ($\subset$ train100) & 23,100 & 50.0 & 649\\
dev (unseen speakers) & 642 & 1.5 & 30\\
test\_unseen (unseen speakers) & 2,676 & 5.7 & 60\\
agree (700 repeated texts) & 1,913 & 3.4 & 165\\
\bottomrule
\end{tabular}
\end{table}


\subsection{Natural Tone Noise, Observed Without a Gold Reference}
No clean reference exists for Fongbe tone marks, but the corpus contains its own measuring instrument: texts read and transcribed by several people. Two transcriptions of the same text are two noisy views of the same tones. We group transcriptions by their tone-less normalised text, align them TBU by TBU, and count, for every ordered pair of aligned tones, how often a tone $a$ in one transcription faces a tone $b$ in the other. On the 1,759 repeated texts of the training portion (4,602 utterances, 172 speakers; 109,476 aligned pairs), the two transcriptions disagree on 3.95\% of tones. If each transcription is corrupted independently at rate $\varepsilon$, pairwise disagreement is close to $2\varepsilon$, hence $\hat\varepsilon = 1.97\%$ per transcription (95\% interval $[1.79, 2.17]\%$ from a bootstrap over texts, Section~\ref{sec:estimation}). The factor two neglects the probability that both transcriptions err at the same position, of order $\varepsilon^2\approx0.04\%$.

The noise is far from uniform. Of the disagreements that involve a high tone, 89\% oppose it to \ttone{u}: the dominant error is not a wrong tone but a high tone that was never written. We keep the row-normalised off-diagonal counts as a drift matrix $\hat Q$, with zero diagonal, and call
\begin{equation}
T_{\mathrm{nat}} = (1-\hat\varepsilon)\,I + \hat\varepsilon\,\hat Q
\label{eq:tnat}
\end{equation}
the natural channel of the corpus. Its \ttone{h}$\to$\ttone{u} entry is 0.018. As a human reference level, two transcriptions of the same \emph{agree} text, scored against each other with the tone error rate of Section~\ref{sec:setup}, differ on 4.0\% of tones.

\subsection{Controlled Omissions}\label{sec:injection}
Synthetic noise serves three purposes in this study, and its design follows from them. First, it provides a ground truth: with the channel known, we can measure how far a learned or estimated channel is from it, and how much of the benefit of the true channel survives when it is not available. Second, it provides a dose: the natural noise of the released labels ($\hat\varepsilon\approx2\%$) is too mild to move the decisions of a fine-tuned model (Section~\ref{sec:resA}), and varying the omission rate shows where correction starts to pay. Third, it provides a realistic case of strong noise: before the corpus was reviewed, a quarter of its word forms appeared with more than one tonal spelling~\cite{laleye2026jml}, and transcriptions produced without such a review, by less trained annotators or under time pressure, can be expected to omit many more high tones than the released labels do. We do not claim that the noise of any particular corpus follows Eq.~\eqref{eq:inject}; we claim that it reproduces the two properties of the observed noise that matter for a tone channel, its direction (\ttone{h}$\to$\ttone{u}) and its dependence on the annotator, at rates that make the effect of a correction measurable.

We therefore inject omissions into the \emph{training} labels of train50, and leave development and test labels untouched, so that every system is evaluated against the same references and an improvement cannot come from a change of reference. Each \ttone{h} becomes \ttone{u} with probability
\begin{equation}
r_s = 2\,\bar r\,u_s,\qquad u_s\sim\mathcal{U}(0,1)\ \text{drawn once per speaker},
\label{eq:inject}
\end{equation}
so that omission rates vary across speakers around a mean $\bar r\in\{0.1,0.2,0.3\}$, as they would across annotators of different care. Speaker rates are uniform rather than concentrated around the mean because annotators of a real corpus differ in care, and a correction with a single corpus-level rate must then cope with rates between 0 and $2\bar r$. All draws are deterministic hashes of (speaker, utterance, position, seed): a written label does not change between epochs, and a given seed produces the same corruption for every system compared under it. With seed~0 the injection flips 20,843, 41,814 and 62,666 labels, that is 9.9\%, 19.9\% and 29.8\% of the 210,338 high tones of train50, or 3.6\%, 7.2\% and 10.8\% of its 578,056 tone labels. At $\bar r=0.3$, one speaker in six (in expectation) loses more high tones than it keeps. Different seeds draw different speaker rates, so seed-to-seed comparisons also vary the noise realisation. Concretely, $u_s$ is the CRC-32 checksum of the string \texttt{spk|$s$|seed} divided by $2^{32}$, and the label at position $k$ of utterance $x$ is flipped when the checksum of \texttt{tok|$x$|$k$|seed}, scaled in the same way, is below $r_s$ (function \texttt{inject} of \texttt{training/finetune.py}); any reader can therefore regenerate the exact corrupted labels of every run.

The same deterministic rule is applied to every transcription of a repeated text, including those outside train50. The repeated texts used for estimation (Section~\ref{sec:estimation}) therefore observe exactly the channel that corrupts the training labels, as they would in a corpus where the same annotators transcribed both.

\section{Tone-Noise Correction in CTC}\label{sec:method}

\subsection{Noise Model}
Let $x$ be an utterance of speaker $s$, $y$ its correct tone-marked transcription and $\tilde y$ the transcription that was actually written. We assume that the annotator reproduces the segments of $y$ and corrupts only its tones, each TBU $i$ independently, through a $5\times5$ row-stochastic channel:
\begin{equation}
P(\tilde\tau_i = b \mid \tau_i = a, x, s) = T_s[a,b].
\label{eq:channel}
\end{equation}
Given the true tone, the channel ignores the audio, and it may depend on the speaker, our proxy for the unknown annotator or transcription batch. The repeated transcriptions are consistent with this model: their tone disagreements are dominated by one pair of tones, high against unmarked (Section~\ref{sec:data}).

\subsection{Forward Correction on the Tone Tier}
The CTC inventory~\cite{graves2006ctc} has 59 symbols: blank, word boundary, 22 consonants and 35 toned vowels (7 vowels $\times$ 5 tones). A linear layer and a softmax on top of the encoder give the clean emission $p(c\mid t)$ of every frame $t$. Plain CTC minimises
\begin{equation}
\mathcal{L}(p) = -\log \sum_{\pi\in\mathcal{B}^{-1}(\tilde y)} \prod_t p(\pi_t\mid t),
\label{eq:ctc}
\end{equation}
where $\mathcal{B}$ collapses repeats and removes blanks. It trains $p$ to reproduce the written tones, omissions included.

Forward correction~\cite{patrini2017making} passes the toned-vowel block of every frame through the channel, separately for each vowel $v$, during training only:
\begin{equation}
\tilde p(v,\tilde\tau\mid t) = \sum_{\tau} p(v,\tau\mid t)\,T[\tau,\tilde\tau],
\label{eq:corr}
\end{equation}
while consonants, word boundary and blank keep their clean probabilities. The result is still a distribution over the 59 symbols, and the loss is Eq.~\eqref{eq:ctc} with $\tilde p$ in place of $p$, computed on the written transcription. When every label is emitted on a single frame, as in the peaky regime of trained CTC models, corrupting frames is the same as corrupting labels and the corrected likelihood is exactly that of Eq.~\eqref{eq:channel}:
\begin{equation}
P(\tilde y\mid x,s) = \sum_{y\in\mathcal{Y}(\tilde y)} P(y\mid x)\prod_i T_s[\tau_i,\tilde\tau_i],
\end{equation}
where $\mathcal{Y}(\tilde y)$ is the set of transcriptions with the segments of $\tilde y$. Otherwise it approximates independent per-frame corruption. At inference the clean emission $p$ is decoded; no speaker identity is needed, and decoding costs exactly what it costs without correction. In training, the channel adds a $5\times5$ product per vowel and frame.

\paragraph{Effect on the gradient.}
Let $u_{v,\tau}$ be the logit of symbol $(v,\tau)$ at frame $t$. For a frame aligned with the written label $(v,\tilde\tau)$,
\begin{equation}
\frac{\partial \log\tilde p(v,\tilde\tau\mid t)}{\partial u_{v,\tau}} = r_t(\tau\mid\tilde\tau) - p(v,\tau\mid t),
\qquad
r_t(\tau\mid\tilde\tau) = \frac{p(v,\tau\mid t)\,T[\tau,\tilde\tau]}{\sum_{\tau'} p(v,\tau'\mid t)\,T[\tau',\tilde\tau]},
\label{eq:grad}
\end{equation}
weighted in the CTC loss by the occupancy of that label at frame $t$; every other logit $u_c$ receives $-p(c\mid t)$, as in plain CTC. Plain CTC has the same form with the one-hot target $\mathbb{1}[\tau=\tilde\tau]$ in place of $r_t$. The correction thus replaces the written tone by $r_t$, the model's own posterior over the true tone given what was written. Under a channel that moves mass from \ttone{h} to \ttone{u}, a written \ttone{u} on a frame where the model hears a high tone keeps part of its credit on \ttone{h}, whereas a written \ttone{h}, which omissions cannot produce, stays almost one-hot. With $T=I$ the target is one-hot and the correction is plain CTC.

\subsection{Why a Jointly Learned Channel Collapses}\label{sec:collapse}
The standard way to obtain an unknown $T$ is to learn it with the model~\cite{sukhbaatar2015training,goldberger2017training}, under a penalty that favours the least-noise explanation of the labels~\cite{tanno2019learning}. Let $\mathcal{F}$ be the set of emissions the network can produce and $L(p,T)$ the corrected CTC likelihood of the written data.

\begin{proposition}\label{prop:invariance}
If $p\in\mathcal{F}$ and the corrected emission $\tilde p = pT$ of Eq.~\eqref{eq:corr} also lies in $\mathcal{F}$, then $L(p,T) = L(\tilde p, I)$. Every channel reachable in this way attains the likelihood of an uncorrected model, and any penalty that increases with the noise rate selects $T=I$ among them.
\end{proposition}
\begin{proof}
The corrected likelihood depends on $(p,T)$ only through the per-frame emissions $\tilde p$, which the model $(\tilde p, I)$ produces directly.
\end{proof}

The proposition is elementary; its consequence is not. Noisy labels alone can identify $T$ only through what the model \emph{cannot} represent, and a fully fine-tuned 95M-parameter encoder with a free output layer can represent $pT$ for every channel of interest. Two forces then push the learned channel towards the identity. The first is the penalty, which is the only term of the objective that distinguishes the equivalent solutions. The second is the early fit of the clean majority~\cite{arpit2017closer}: once the model emits calibrated noisy posteriors, the likelihood surface is flat in the noise rate.

The argument also says what would make a learned channel work. If the penalty is removed, nothing selects $T=I$ any more, and the solution reached depends on the parameterisation and on optimisation. If, in addition, the channel family is reduced to the form of the noise (a single \ttone{h}$\to$\ttone{u} rate rather than a full drift matrix), the set of equivalent solutions shrinks, and the gradient of Eq.~\eqref{eq:grad} on frames where the acoustics clearly carry a high tone pulls the rate towards the value that explains the written \ttone{u}. We test both changes in Section~\ref{sec:results}. Neither contradicts the proposition: they remove the term that exploits the invariance, and constrain the family on which it acts.

\subsection{Five Tone Channels}\label{sec:channels}
All systems share the encoder, the output layer, the data and the training schedule, and differ only in $T$.

\paragraph{Base.} No correction, $T=I$.

\paragraph{Learned, full.} A speaker-conditioned channel
\begin{equation}
T_s = (1-\varepsilon_s)\,I + \varepsilon_s Q,\qquad \varepsilon_s = \varepsilon_{\max}\,\sigma(a+b_s),
\label{eq:tonic}
\end{equation}
where $Q$ is row-stochastic with zero diagonal, shared by all speakers and parameterised by $5\times5$ logits initialised at $\log\hat Q$; only the intensity $\varepsilon_s$ depends on the speaker. The offset $a$ starts at $\operatorname{logit}(\hat\varepsilon/\varepsilon_{\max})$, so that training starts from the measured noise, and the speaker offsets $b_s$ start at zero: 675 parameters for 649 speakers, against 94.4M for the network. They are trained by a separate Adam optimiser, so that the weight decay and schedule of the network do not freeze them, under the penalty $\lambda_\varepsilon\,\mathbb{E}[\varepsilon_s] + \lambda_b\,\overline{b_s^2}$.

\paragraph{Learned, restricted.} The family of the injected noise: a fixed natural channel followed by a learned omission rate,
\begin{equation}
T = T_{\mathrm{nat}}\,T_r,\qquad T_r = I + r\,(e_{\ttone{h}}e_{\ttone{u}}^{\top} - e_{\ttone{h}}e_{\ttone{h}}^{\top}),\qquad r = \varepsilon_{\max}\,\sigma(a),
\label{eq:restricted}
\end{equation}
with one free parameter, initialised so that $r=\hat\varepsilon$. We train it with the least-noise penalty $\lambda_\varepsilon r$ and without it ($\lambda_\varepsilon=0$).

\paragraph{Known (oracle).} A fixed channel with no free parameter. On real labels we use $T_{\mathrm{nat}}$ of Eq.~\eqref{eq:tnat}. Under synthetic omissions a written label first goes through the natural channel and is then possibly turned from \ttone{h} into \ttone{u}, so we compose the two at the true mean rate, $T = T_{\mathrm{nat}}\,T_{\bar r}$ with $T_{\bar r}$ as in Eq.~\eqref{eq:restricted}. For $\bar r=0.3$ its \ttone{h} row is $(0.686,\,0.0004,\,0.0017,\,0,\,0.312)$ over (\ttone{h}, \ttone{l}, \ttone{r}, \ttone{f}, \ttone{u}); its \ttone{h}$\to$\ttone{u} entry is 0.116, 0.214 and 0.312 for $\bar r = 0.1, 0.2, 0.3$, and the other rows stay within 2\% of the identity. It uses information that a real corpus does not give, and serves as an upper reference. To measure how much of its benefit survives an error on the rate, we also train it with a misspecified rate of 0.15 and 0.45 at a true mean of 0.3.

\paragraph{Estimated.} A fixed channel estimated from repeated transcriptions (Section~\ref{sec:estimation}), with no access to the injected rate.

\subsection{Estimating the Channel From Repeated Transcriptions}\label{sec:estimation}
Let $C[a,b]$ count the ordered pairs of aligned tones $(a,b)$ between two transcriptions of the same text, computed on the labels the model is trained on. Two estimators follow from two assumptions on the noise.

\paragraph{Symmetric estimator.} If corruption is symmetric, $T=(1-\varepsilon)I+\varepsilon Q$, pairwise disagreement estimates $2\varepsilon$ and the off-diagonal counts estimate $Q$ (Algorithm~\ref{alg:est}, lines 1--4). This is how we obtain $T_{\mathrm{nat}}$. Under one-way omissions it is misspecified: an omission makes the pair (\ttone{h}, \ttone{u}) disagree whichever transcription lost the tone, so the estimator splits the evidence between \ttone{h}$\to$\ttone{u} and a \ttone{u}$\to$\ttone{h} drift that does not exist, and in addition averages the omissions over all tones rather than over high tones only.

\paragraph{Directional estimator.} Omissions only remove high tones, so a written \ttone{h} was a true \ttone{h}. Conditioning on a written \ttone{h} in one transcription, the probability that the other transcription shows \ttone{u} is the probability that \emph{it} lost the tone. With two independent transcriptions,
\begin{equation}
P(b=\ttone{u}\mid a=\ttone{h}) = P_0 + (1-P_0)\,r,
\label{eq:directional}
\end{equation}
where $r$ is the mean omission rate added to the natural channel and $P_0$ is the same probability under the natural channel alone. Solving Eq.~\eqref{eq:directional} for $r$ and composing with $T_{\mathrm{nat}}$ gives the estimated channel $\hat T = T_{\mathrm{nat}}\,T_{\hat r}$ (Algorithm~\ref{alg:est}, lines 5--7). In our controlled setting, $P_0$ is measured on the same repeated texts before injection ($P_0 = 0.048$). This is a calibration of the natural component, not knowledge of the injected rate; in a corpus with a single, natural channel, $P_0=0$ and the estimator reduces to $\hat r = P(b=\ttone{u}\mid a=\ttone{h})$. The estimator uses the repeated texts of the whole training portion (1,759 texts), most of which lie outside train50; their utterances are not added to the training set.

\begin{algorithm}[t]
\caption{Tone channel from repeated transcriptions}
\label{alg:est}
\begin{algorithmic}[1]
\REQUIRE pair counts $C$ on the training labels; $C_0$ on the same texts before injection (or $C_0=0$)
\STATE $d \gets \sum_{a\neq b} C[a,b] \,/\, \sum_{a,b} C[a,b]$ \COMMENT{pairwise disagreement}
\STATE $\hat\varepsilon \gets d/2$; \quad $\hat Q[a,\cdot] \gets C[a,\cdot]_{\neq a} \,/\, \sum_{b\neq a} C[a,b]$
\STATE $\hat T_{\mathrm{sym}} \gets (1-\hat\varepsilon) I + \hat\varepsilon \hat Q$ \COMMENT{symmetric estimator}
\STATE \textbf{on natural labels:} $T_{\mathrm{nat}} \gets \hat T_{\mathrm{sym}}$
\STATE $\hat P \gets C[\ttone{h},\ttone{u}] / \sum_b C[\ttone{h},b]$; \quad $P_0 \gets C_0[\ttone{h},\ttone{u}] / \sum_b C_0[\ttone{h},b]$
\STATE $\hat r \gets \operatorname{clip}\big((\hat P - P_0)/(1-P_0),\,0,\,0.95\big)$
\STATE \textbf{return} $\hat T = T_{\mathrm{nat}}\,T_{\hat r}$ \COMMENT{directional estimator}
\end{algorithmic}
\end{algorithm}

\paragraph{Statistical assumptions.} The two estimators rest on explicit assumptions, which we state and check rather than take for granted.
(A1)~\emph{Segmental agreement.} Repeated texts are identified by their tone-less normalised text, so the transcriptions of a text share their segments by construction, and their tone labels are compared vowel by vowel; a further check on the encoded symbol sequences, which would discard a text whose sequences differ, removes none of the 1,759 texts. Transcriptions that differ in their segments are thus never paired, and the estimate concerns tone errors only.
(A2)~\emph{Tone-only, audio-independent corruption} (Eq.~\eqref{eq:channel}). Given the true tone, a transcription error does not depend on the recording. It is the assumption of forward correction itself. We cannot test it directly without a reference, but the disagreements between repeated transcriptions are those of a simple, systematic channel: 89\% of the disagreements that involve a high tone oppose it to \ttone{u}.
(A3)~\emph{Conditional independence of the two transcriptions given the true tones.} Eq.~\eqref{eq:directional} requires that whether one transcription keeps a high tone says nothing about whether the other keeps it. This holds when the two transcriptions come from different annotators, but not when one annotator transcribes the same text twice: an annotator who kept a high tone once is likely to be careful and to keep it again, which makes \ttone{u} after a written \ttone{h} rarer and biases $\hat r$ downwards. In the corpus, 37\% of the ordered pairs (4,348 of 11,852) are pairs of transcriptions by the same speaker, which we use as the proxy of the annotator.
(A4)~\emph{One-way omissions above the natural channel.} The directional estimator attributes every excess \ttone{u} after a written \ttone{h}, beyond the natural level $P_0$, to omissions; it cannot represent added high tones, which the repeated transcriptions show to be rare.
(A5)~\emph{Representativeness.} The repeated texts are transcribed by 172 of the 649 training speakers, and the estimate is a mean over their pairs. It transfers to the training labels if the omission behaviour of these speakers is that of the others; under our injection this holds by construction, since speaker rates are drawn independently of whether a speaker has repeated texts, but in a real corpus it must be assumed.

\begin{figure}[!htbp]
\centering
\includegraphics[width=0.52\linewidth]{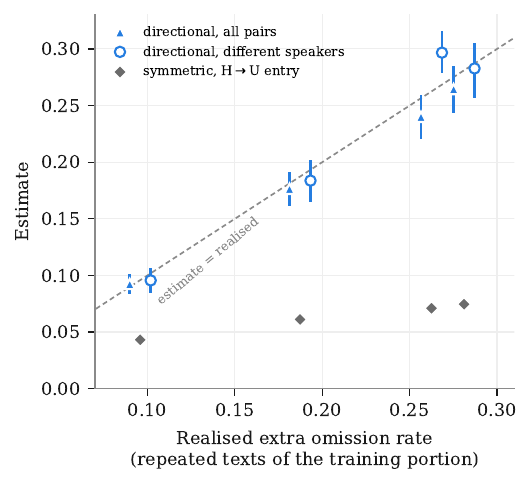}
\caption{Estimates of the extra omission rate against the rate realised on the same repeated texts, in the four noise settings of Table~\ref{tab:est}, before any training. Vertical bars: 95\% bootstrap intervals over texts. Diamonds: \ttone{h}$\to$\ttone{u} entry of the symmetric estimate. Dashed line: perfect estimate.}
\label{fig:est}
\end{figure}

\paragraph{Sampling uncertainty and checks.} Table~\ref{tab:est} reports, before any GPU run, the estimates on the repeated texts, with 95\% intervals from a bootstrap that resamples texts with all their transcriptions (1,000 resamples), and the realised extra omission rate on the same texts. The directional estimator recovers the rate within 10\% relative at every level, and its interval contains the realised rate for $\bar r=0.1$, $0.2$ and $0.3$ with seed~0; with seed~1 it falls slightly short (0.240 $[0.222, 0.258]$ for a realised 0.263). Its residual downward bias is the one predicted by (A3): recomputed on pairs of transcriptions by different speakers only, the estimate moves up in all four settings (0.096, 0.184, 0.283 and 0.297), to within 2\% of the realised rate with seed~0. With seed~1 it overshoots (0.297 for 0.263): different-speaker pairs weight speakers by the number of partners they have rather than by the number of high tones they transcribe, and with heterogeneous speaker rates the two weightings differ. Both versions thus stay within about 13\% of the realised rate, and the misspecification experiments of Section~\ref{sec:resC} show that an error of this size, or even a factor of two, costs little. We use the all-pairs estimate in training, as decided before the runs. The symmetric estimator, at $\bar r=0.3$, returns $\hat\varepsilon = 0.076$, with an \ttone{h}$\to$\ttone{u} entry of 0.075, about a quarter of the realised omission rate, and a spurious \ttone{u}$\to$\ttone{h} entry of 0.074, as predicted above. Training then uses $\hat T$ exactly as the oracle uses its $T$: fixed, with no free parameter. Figure~\ref{fig:est} draws the same estimates against the realised rate. The directional estimates follow the diagonal from 10\% to 30\% of omitted high tones, so the estimator tracks the strength of the noise as it grows rather than being right at a single level, whereas the symmetric estimate stays between 0.04 and 0.075 whatever the realised rate, about a quarter of the omissions at the strongest level. The script \texttt{evaluation/estimation\_uncertainty.py} reproduces Table~\ref{tab:est} and Figure~\ref{fig:est} from the public splits.

\begin{table}[!htbp]
\caption{Estimates of the extra omission rate from the 1,759 repeated texts of the training portion, before training. Realised: share of high tones of these texts flipped by the injection. 95\% intervals: bootstrap over texts. Natural labels: $\hat\varepsilon = 1.97\%$ $[1.79, 2.17]$, $P_0 = 0.048$ $[0.044, 0.053]$.}
\label{tab:est}
\small
\begin{tabular}{@{}lrrrr@{}}
\toprule
$\bar r$ (seed) & realised & $\hat r$, all pairs & $\hat r$, different speakers & symmetric \ttone{h}$\to$\ttone{u}\\
\midrule
0.1 (0) & 0.096 & 0.092 [0.085, 0.100] & 0.096 [0.086, 0.105] & 0.043\\
0.2 (0) & 0.187 & 0.177 [0.162, 0.190] & 0.184 [0.166, 0.201] & 0.061\\
0.3 (0) & 0.281 & 0.265 [0.245, 0.284] & 0.283 [0.258, 0.304] & 0.075\\
0.3 (1) & 0.263 & 0.240 [0.222, 0.258] & 0.297 [0.280, 0.314] & 0.071\\
\bottomrule
\end{tabular}
\end{table}

\section{Experimental Setup}\label{sec:setup}

\subsection{Encoders and Fine-Tuning}
Our main encoder is mHuBERT-147~\cite{zanonboito2024mhubert}, a 95M-parameter multilingual HuBERT whose pre-training covers Ewe and Yoruba but not Fon. To check that the conclusions do not hinge on one encoder, we also fine-tune two 300M-parameter wav2vec~2.0 models, XLS-R~\cite{babu2022xlsr} and MMS-300M~\cite{pratap2024mms}, the latter pre-trained on about 500,000 hours in more than 1,400 languages, including the read speech of its labelled set, which covers Fon. All transformer layers are fine-tuned and the convolutional front end stays frozen. A single linear layer maps the last hidden state to the 59 CTC symbols. Encoders with a layer-normalised front end (XLS-R, MMS) receive an attention mask; mHuBERT, whose front end uses group normalisation, receives zero-padded audio without a mask, as recommended for this family.

We optimise with AdamW, a learning rate of $5\cdot10^{-5}$ for the encoder and $10^{-3}$ for the output layer, and a weight decay of 0.01. The learning rate rises linearly over the first 10\% of the steps and then decays linearly to zero; the encoder stays frozen for the first 1,000 steps, so that the randomly initialised output layer does not send large gradients into it. Regularisation is limited to time masking (probability 0.05) and layer drop (0.05). Batches are buckets of utterances of similar length, capped at 160~s of padded audio per GPU for mHuBERT and 100~s for the larger encoders, which also use gradient checkpointing. Models trained on train100 run for 8 epochs and those trained on train50 for 12, so that both see a comparable number of updates. We keep the checkpoint with the lowest syllable error rate on the development set and decode greedily, without a language model: the comparisons concern the acoustic model, and a language model trained on the same noisy transcriptions would reintroduce the noise we study.

\subsection{Correction Settings}
Every corrected system switches its channel on after a warm-up of 2,000 optimiser steps, so that the acoustics first explain the majority of the labels; the base system follows the same schedule without channel. The full learned channel uses $\varepsilon_{\max}=0.3$ on real labels and $0.7$ under synthetic omissions, where speaker rates reach $2\bar r$; its parameters are updated by Adam with a learning rate of $10^{-2}$, with $\lambda_\varepsilon = 0.02$ and $\lambda_b = 10^{-3}$. The restricted learned channel of Eq.~\eqref{eq:restricted} uses the same optimiser and $\varepsilon_{\max}=0.7$, with $\lambda_\varepsilon = 0.02$ (penalised) or $\lambda_\varepsilon = 0$ (unpenalised). Known, misspecified and estimated channels are fixed and have no free parameter. The estimated channel is computed once, before training, from the 1,759 repeated texts of the training portion (Algorithm~\ref{alg:est}).

As a correction-free baseline against label noise, we add label smoothing~\cite{szegedy2016rethinking} to the CTC loss: the cross-entropy between every valid frame's emission and the uniform distribution over the 59 symbols, with weight 0.1. It spreads probability mass uniformly instead of along the structure of the noise.

Two further baselines complete the comparison; neither uses the true rate. The first revises the estimated channel during training, in the spirit of T-Revision~\cite{xia2019anchor}: a slack matrix $\Delta$, initialised at zero, is added to the estimated channel $\hat T$, and the sum is clipped at $10^{-6}$ and renormalised by rows, $T = \mathrm{norm}\big(\max(\hat T + \Delta, 10^{-6})\big)$. $\Delta$ is the only channel parameter; it is switched on after the warm-up, trained by Adam with a learning rate of $10^{-4}$, and receives no penalty. ToNiC thus supplies the initial matrix that T-Revision obtains from near-anchor examples. The second replaces the CTC loss by generalised cross-entropy~\cite{zhang2018generalized} with $q=0.7$. Since CTC gives a likelihood per utterance rather than per frame, we apply it to the per-token likelihood $p = \exp(-\mathcal{L}_{\mathrm{CTC}}/|y|)$, where $|y|$ is the length of the label sequence, and minimise $(1-p^{q})/q$ after the warm-up, with plain CTC before.

\subsection{Experimental Blocks}
\paragraph{Experimental programme.} Table~\ref{tab:programme} lists all the experiments of this study: 40 fine-tuning runs of 95M- to 315M-parameter encoders, grouped by the question they answer, together with the estimation checks that require no training. Twenty-nine runs were executed in public Kaggle sessions on two T4 GPUs and eleven on a single A100 GPU (Google Colab), with the same code and run definitions and the same effective batch size (Section~\ref{sec:compute}). Most paired comparisons involve runs executed on the same hardware; those that cross hardware are marked in the tables (MMS-300M against the other encoders, the known channel with seed~1, and the revised channel and generalised cross-entropy against the systems trained on the T4s). As a check, the third seed of the uncorrected model on real labels, trained on the A100, differs from seed~0, trained on the T4s, by $-0.03$ TER points $[-0.14, +0.08]$, less than the two T4 seeds differ from each other ($+0.23$); the change of hardware does not shift the results beyond seed variation.

\begin{table}[!htbp]
\caption{Experimental programme. Every run is identified in \texttt{kaggle/run\_plan.py}; Appendix~\ref{app:repro} maps runs to tables and figures.}
\label{tab:programme}
\small
\begin{tabular}{@{}>{\raggedright\arraybackslash}p{0.3\linewidth}>{\raggedright\arraybackslash}p{0.46\linewidth}r@{}}
\toprule
Question & Systems & Runs\\
\midrule
Does the natural noise of the released labels need correction? & none, learned full, known $T_{\mathrm{nat}}$; three seeds for none and learned & 8\\
How much does omission noise hurt, and how much does the true channel repair? & none, oracle, learned full at $\bar r\in\{0.1,0.2,0.3\}$; three seeds at 0.3, two at 0.2 & 15\\
Can the channel be obtained without the true rate? & estimated (directional, symmetric), learned restricted (with and without penalty), misspecified rates, at 0.3 and 0.2; two seeds for the main ones & 10\\
How does ToNiC compare with other noise-robust training? & label smoothing; revision of the estimated channel; generalised cross-entropy & 5\\
Does the encoder matter? & XLS-R 300M, MMS-300M, real labels & 2\\
Is the estimator accurate before training? & directional and symmetric estimates, bootstrap intervals, independence check, four noise settings & ---\\
\bottomrule
\end{tabular}
\end{table}


\paragraph{Real labels.} mHuBERT-147 on train100 with the base, full learned and known ($T_{\mathrm{nat}}$) channels, with three seeds for the base and full learned channels and two for the known channel.

\paragraph{Controlled omissions.} mHuBERT-147 on train50 with injected omissions at $\bar r\in\{0.1,0.2,0.3\}$. At every rate we train the base, full learned and oracle systems. At $\bar r=0.3$, the rate at which omissions hurt most, we add the restricted learned channel with and without penalty, the misspecified oracle at 0.15 and 0.45, the estimated channel (directional and symmetric) and label smoothing; the directional estimate is also run at $\bar r=0.2$. The base and oracle systems at $\bar r=0.3$ are trained with three seeds; since the seed also draws the speaker omission rates, these runs vary both initialisation and noise realisation. The directional estimate and the unpenalised restricted channel are also trained with seed~1, as are the base, oracle and estimated systems at $\bar r=0.2$. The revised estimated channel and generalised cross-entropy are trained at $\bar r=0.3$ with seeds 0 and~1.

\paragraph{Other encoders.} XLS-R and MMS-300M on train100, real labels, base system, one seed each.

\subsection{Metrics}
The syllable error rate (\textbf{SER}) is the edit distance over toned syllables divided by the number of reference syllables. The tone error rate (\textbf{TER}) aligns tone-less syllables and counts tone mismatches among segmental matches only, so that it isolates tone from segmental errors. Character and word error rates (\textbf{CER}, \textbf{WER}) count a vowel and its tone as one unit; we also report their tone-less variants. On \emph{agree} we add $\TER_{\mathrm{agreed}}$, the TER restricted to positions where all transcriptions of a text carry the same tone: it scores a system only where human annotators agree, and is therefore insensitive to the noise of the reference itself.

\subsection{Statistics}
All intervals are 95\% speaker-cluster bootstrap intervals~\cite{bisani2004bootstrap}: speakers of the test set are resampled with replacement, with all their utterances, and the metric is recomputed from the pooled counts (500 resamples for single systems). For differences between two systems, both are evaluated on the same 1,000 resamples (paired bootstrap), which removes the shared variation due to the test speakers. These intervals cover speaker sampling only. Training seeds add a second source of variation, which the bootstrap does not see; we therefore report, next to every difference, the gap between seeds of the same system, and call an effect reliable only when its interval excludes zero \emph{and} it exceeds that gap. On real labels, two seeds of the base system differ by $+0.67$ SER points (95\% CI $[0.47, 0.86]$) and $+0.23$ TER points ($[0.09, 0.37]$), which sets the scale.

\subsection{Compute and Reproducibility}\label{sec:compute}
All models are trained in mixed precision on two NVIDIA T4 GPUs with distributed data parallelism, in Kaggle sessions of at most 12~hours; checkpoints every 30 minutes and an exact mid-epoch resume let a run span several sessions without changing its result. A run on train50 takes about 1.6~h and a run of mHuBERT on train100 about 2.2~h. These 29 runs fit in the free Kaggle quota of 30 GPU-hours per week, which we see as part of the contribution: every experiment can be reproduced without dedicated hardware. The other eleven runs (the third seed on real labels, the known channel with seed~1, MMS-300M, the seed-1 runs at $\bar r=0.2$, and the revised channel and generalised cross-entropy) were trained on a single NVIDIA A100 (40~GB) in Google Colab, with the notebook \texttt{colab/colab\_train.ipynb} of the repository. The run definitions are the same; the buckets are twice as large (320~s of padded audio for mHuBERT-147, 200~s for MMS-300M), so that the effective batch and the number of optimiser steps per epoch equal those of the two T4 GPUs. On the A100 a run on train50 takes about 0.5~h, a run of mHuBERT on train100 about 0.7~h and the MMS-300M run about 2~h, about 8 GPU-hours in all; the same runs fit in the free Kaggle quota at about three times the duration. Splits, code, run definitions and notebooks are public (see the Data and Code Availability statement), and Appendix~\ref{app:repro} lists every resource, the steps that reproduce each table and figure, and all hyper-parameters.

Three choices make the study reproducible by a third party with the same free resources. (i)~Everything that is random in the data is a deterministic function of the seed: the speaker-disjoint splits are rebuilt from the corpus and checked against published SHA-256 sums, the injected omissions are checksums of (speaker, utterance, position, seed) (Section~\ref{sec:injection}), and the order of the length-sorted batches is drawn from (seed, epoch). (ii)~Every run is defined by a single identifier, such as \texttt{B\_inj30\_estT\_s1}, which \texttt{kaggle/run\_plan.py} maps to the exact command line of \texttt{training/finetune.py}; the same identifier names the output folder, whose \texttt{config.json} records all arguments. (iii)~Every run writes its per-epoch log, its test hypotheses and its scores, and all statistics of this article are recomputed from these files by scripts of the repository, never typed by hand. The initialisation is seeded too, but some GPU kernels, among them the backward pass of the CTC loss, are not bitwise deterministic, so a retrained model can differ slightly from ours; this is one more reason why we report seed variation next to every comparison.

\section{Results}\label{sec:results}
All numbers are on test\_unseen (60 speakers never seen in training) unless stated otherwise. Differences are paired speaker-cluster bootstrap estimates with 95\% intervals (Section~\ref{sec:setup}); negative values favour the first system. Table~\ref{tab:paired} collects all paired comparisons.

\begin{table}[!htbp]
\caption{Paired differences in TER and SER points (first system minus second) on test\_unseen, with 95\% speaker-cluster bootstrap intervals (1{,}000 resamples). Seed 0 unless stated. $^\dagger$: both systems trained on one A100 GPU; $^\ddagger$: the first system trained on the A100, the second on two T4 GPUs; all other pairs: both on two T4 GPUs.}
\label{tab:paired}
\small
\begin{tabular}{@{}lrr@{}}
\toprule
Comparison & $\Delta$TER & $\Delta$SER\\
\midrule
\multicolumn{3}{@{}l}{\emph{Seed yardsticks}}\\
none, real labels: seed 1 $-$ seed 0 & $+0.23$ [$+0.09$, $+0.37$] & $+0.67$ [$+0.47$, $+0.86$]\\
none, $\bar r=0.3$: seed 1 $-$ seed 0 & $-1.01$ [$-1.18$, $-0.84$] & $-1.20$ [$-1.43$, $-0.99$]\\
oracle, $\bar r=0.3$: seed 1 $-$ seed 0 & $+0.14$ [$+0.01$, $+0.28$] & $+0.08$ [$-0.11$, $+0.29$]\\
none, real labels: seed 2 $-$ seed 0$^\ddagger$ & $-0.03$ [$-0.14$, $+0.08$] & $-0.20$ [$-0.39$, $-0.01$]\\
\midrule
\multicolumn{3}{@{}l}{\emph{Real labels}}\\
learned, full $-$ none & $+0.00$ [$-0.11$, $+0.11$] & $-0.04$ [$-0.19$, $+0.11$]\\
learned, full $-$ none (seed 1) & $-0.29$ [$-0.39$, $-0.21$] & $-0.74$ [$-0.94$, $-0.54$]\\
learned, full $-$ none (seed 2)$^\dagger$ & $-0.02$ [$-0.11$, $+0.08$] & $-0.02$ [$-0.19$, $+0.18$]\\
known $T_{\mathrm{nat}}$ $-$ none & $-0.03$ [$-0.15$, $+0.08$] & $-0.00$ [$-0.16$, $+0.14$]\\
known $T_{\mathrm{nat}}$ $-$ none (seed 1)$^\ddagger$ & $-0.37$ [$-0.49$, $-0.24$] & $-1.21$ [$-1.42$, $-1.01$]\\
XLS-R $-$ mHuBERT-147 (none) & $-0.88$ [$-1.07$, $-0.72$] & $-3.22$ [$-3.71$, $-2.80$]\\
MMS-300M $-$ mHuBERT-147 (none)$^\ddagger$ & $-0.85$ [$-1.03$, $-0.66$] & $-3.53$ [$-4.07$, $-3.05$]\\
MMS-300M $-$ XLS-R (none)$^\ddagger$ & $+0.03$ [$-0.09$, $+0.16$] & $-0.31$ [$-0.50$, $-0.11$]\\
\midrule
\multicolumn{3}{@{}l}{\emph{Oracle channel}}\\
$\bar r=0.1$: oracle $-$ none & $-0.19$ [$-0.30$, $-0.07$] & $-0.11$ [$-0.31$, $+0.09$]\\
$\bar r=0.2$: oracle $-$ none (seed 0) & $-0.07$ [$-0.23$, $+0.10$] & $+0.47$ [$+0.21$, $+0.76$]\\
$\bar r=0.2$: oracle $-$ none (seed 1)$^\dagger$ & $-0.12$ [$-0.24$, $-0.00$] & $-0.11$ [$-0.32$, $+0.08$]\\
$\bar r=0.3$: oracle $-$ none (seed 0) & $-1.93$ [$-2.13$, $-1.76$] & $-1.91$ [$-2.15$, $-1.71$]\\
$\bar r=0.3$: oracle $-$ none (seed 1) & $-0.78$ [$-1.00$, $-0.58$] & $-0.62$ [$-0.87$, $-0.39$]\\
$\bar r=0.3$: oracle $-$ none (seed 2) & $-1.35$ [$-1.60$, $-1.11$] & $-1.24$ [$-1.55$, $-0.90$]\\
\midrule
\multicolumn{3}{@{}l}{\emph{Without the true rate, $\bar r=0.3$, seed 0}}\\
estimated (directional) $-$ none & $-1.68$ [$-1.87$, $-1.50$] & $-1.52$ [$-1.75$, $-1.31$]\\
estimated (directional) $-$ oracle & $+0.25$ [$+0.11$, $+0.39$] & $+0.40$ [$+0.20$, $+0.59$]\\
estimated (symmetric) $-$ none & $+0.14$ [$-0.00$, $+0.28$] & $+0.26$ [$+0.08$, $+0.44$]\\
estimated (symmetric) $-$ estimated (directional) & $+1.82$ [$+1.64$, $+2.02$] & $+1.78$ [$+1.58$, $+1.99$]\\
learned, restricted, penalised $-$ none & $-0.26$ [$-0.42$, $-0.11$] & $-0.36$ [$-0.57$, $-0.18$]\\
learned, restricted, no penalty $-$ none & $-1.68$ [$-1.87$, $-1.50$] & $-1.48$ [$-1.72$, $-1.27$]\\
learned, restricted, no penalty $-$ oracle & $+0.25$ [$+0.13$, $+0.39$] & $+0.43$ [$+0.22$, $+0.64$]\\
learned, restricted: no penalty $-$ penalised & $-1.42$ [$-1.63$, $-1.22$] & $-1.12$ [$-1.38$, $-0.86$]\\
oracle, rate 0.15 $-$ none & $-1.52$ [$-1.69$, $-1.36$] & $-1.59$ [$-1.78$, $-1.42$]\\
oracle, rate 0.45 $-$ none & $-1.45$ [$-1.68$, $-1.23$] & $-1.60$ [$-1.85$, $-1.35$]\\
label smoothing $-$ none & $-0.47$ [$-0.65$, $-0.30$] & $-0.32$ [$-0.54$, $-0.11$]\\
learned, full $-$ none & $-0.20$ [$-0.34$, $-0.05$] & $-0.39$ [$-0.58$, $-0.21$]\\
\midrule
\multicolumn{3}{@{}l}{\emph{Without the true rate, $\bar r=0.3$, seed 1 (against seed-1 systems)}}\\
estimated (directional) $-$ none & $-0.66$ [$-0.87$, $-0.49$] & $-0.08$ [$-0.30$, $+0.12$]\\
estimated (directional) $-$ oracle & $+0.12$ [$-0.03$, $+0.27$] & $+0.54$ [$+0.35$, $+0.76$]\\
learned, restricted, no penalty $-$ none & $-0.65$ [$-0.90$, $-0.42$] & $-0.16$ [$-0.43$, $+0.09$]\\
learned, restricted, no penalty $-$ oracle & $+0.13$ [$-0.01$, $+0.27$] & $+0.46$ [$+0.27$, $+0.66$]\\
\midrule
\multicolumn{3}{@{}l}{\emph{$\bar r=0.2$}}\\
estimated (directional) $-$ none & $-0.54$ [$-0.66$, $-0.42$] & $-0.54$ [$-0.73$, $-0.36$]\\
estimated (directional) $-$ oracle & $-0.47$ [$-0.61$, $-0.35$] & $-1.02$ [$-1.25$, $-0.78$]\\
estimated (directional) $-$ none (seed 1)$^\dagger$ & $-0.09$ [$-0.25$, $+0.07$] & $-0.14$ [$-0.36$, $+0.04$]\\
estimated (directional) $-$ oracle (seed 1)$^\dagger$ & $+0.03$ [$-0.09$, $+0.17$] & $-0.03$ [$-0.22$, $+0.14$]\\
\midrule
\multicolumn{3}{@{}l}{\emph{Revision and generalised cross-entropy, $\bar r=0.3$ (A100 against T4 systems$^\ddagger$)}}\\
revised $-$ none (seed 0) & $-1.95$ [$-2.15$, $-1.77$] & $-2.22$ [$-2.45$, $-2.01$]\\
revised $-$ estimated (seed 0) & $-0.27$ [$-0.42$, $-0.13$] & $-0.71$ [$-0.91$, $-0.50$]\\
revised $-$ oracle (seed 0) & $-0.02$ [$-0.18$, $+0.12$] & $-0.31$ [$-0.50$, $-0.11$]\\
revised $-$ none (seed 1) & $-1.06$ [$-1.27$, $-0.89$] & $-1.40$ [$-1.68$, $-1.16$]\\
revised $-$ estimated (seed 1) & $-0.40$ [$-0.55$, $-0.26$] & $-1.32$ [$-1.57$, $-1.08$]\\
revised $-$ oracle (seed 1) & $-0.29$ [$-0.40$, $-0.16$] & $-0.78$ [$-0.95$, $-0.59$]\\
gen.\ cross-entropy $-$ none (seed 0) & $-0.86$ [$-1.00$, $-0.73$] & $-1.08$ [$-1.29$, $-0.89$]\\
gen.\ cross-entropy $-$ estimated (seed 0) & $+0.82$ [$+0.62$, $+1.03$] & $+0.43$ [$+0.18$, $+0.71$]\\
gen.\ cross-entropy $-$ none (seed 1) & $+0.20$ [$+0.03$, $+0.37$] & $+0.16$ [$-0.06$, $+0.37$]\\
gen.\ cross-entropy $-$ estimated (seed 1) & $+0.86$ [$+0.70$, $+1.02$] & $+0.24$ [$-0.00$, $+0.48$]\\
\bottomrule
\end{tabular}
\end{table}

\subsection{Real Labels}\label{sec:resA}
Table~\ref{tab:real} reports the systems trained on train100 with the labels as released. With the natural noise of the released labels, every system already writes 99.0--100.6\% as many high tones as the references contain. Over three seeds, the full learned channel changes the tone error rate by $+0.00$, $-0.29$ and $-0.02$ points against the uncorrected model of the same seed, and the known channel by $-0.03$ and $-0.37$ points over two (Table~\ref{tab:paired}). The two larger differences both occur with seed~1, whose uncorrected model is the weakest of the three (6.10\% against 5.86 and 5.83\%), and every corrected model lies within 5.73--5.86\%, the range of the other two uncorrected seeds. Correction never hurts on these labels but does not help reliably either: the reviewed labels of the corpus need no correction, and the high-tone ratio says so before any corrected model is trained.

\begin{table}[!htbp]
\caption{Real labels, train100. Error rates in \%; $H$ ratio: high tones written by the system over high tones in the reference. $^\dagger$: trained on one A100 GPU, the others on two T4 GPUs (Section~\ref{sec:compute}).}
\label{tab:real}
\begin{tabular}{@{}llrrrrr@{}}
\toprule
& & \multicolumn{3}{c}{test\_unseen} & agree & \\
\cmidrule(lr){3-5}\cmidrule(lr){6-6}
Encoder & Channel (seed) & SER & TER & WER & TER & $H$ ratio\\
\midrule
mHuBERT-147 & none (0) & 18.48 & 5.86 & 27.43 & 3.87 & 0.991\\
            & none (1) & 19.15 & 6.10 & 28.44 & 4.02 & 0.990\\
            & none (2)$^\dagger$ & 18.28 & 5.83 & 27.24 & 3.87 & 0.994\\
            & learned, full (0) & 18.44 & 5.86 & 27.19 & 3.88 & 0.993\\
            & learned, full (1) & 18.41 & 5.80 & 27.48 & 3.85 & 0.998\\
            & learned, full (2)$^\dagger$ & 18.26 & 5.81 & 27.25 & 3.81 & 0.990\\
            & known $T_{\mathrm{nat}}$ (0) & 18.48 & 5.83 & 27.35 & 3.82 & 0.990\\
            & known $T_{\mathrm{nat}}$ (1)$^\dagger$ & 17.95 & 5.73 & 26.65 & 3.74 & 0.995\\
\midrule
XLS-R 300M  & none (0) & 15.26 & 4.98 & 23.04 & 3.39 & 1.004\\
MMS-300M    & none (0)$^\dagger$ & 14.95 & 5.01 & 22.32 & 3.27 & 1.006\\
\bottomrule
\end{tabular}
\end{table}

Changing the encoder matters far more. XLS-R, with three times the parameters of mHuBERT-147, lowers the syllable error rate by 3.22 points $[2.80, 3.71]$ and the tone error rate by 0.88 points $[0.72, 1.07]$ with the same data and schedule. MMS-300M, of the same size but pre-trained on data that include Fon, lowers them by 3.53 $[3.05, 4.07]$ and 0.85 $[0.66, 1.03]$ points. Against XLS-R its tone error rate is the same ($+0.03$ $[-0.09, +0.16]$) and its syllable error rate is 0.31 points lower $[0.11, 0.50]$; these two comparisons cross hardware, and the second is of the order of the seed variation.


\subsection{Controlled Omissions With the True Channel}\label{sec:resB}
Since only the training labels are corrupted and the injected channel is known, this block measures what a correction can achieve when its channel is right, and the next one what remains of it when the channel must be obtained without the true rate. Omissions hurt in proportion to their rate, and they hurt through the high tones. Without correction, the tone error rate rises from 6.74\% at $\bar r=0.1$ to 7.40\% at 0.2 and 8.18--9.19\% at 0.3 (three seeds; Table~\ref{tab:synth}), and the model learns to under-mark: it writes 96.4\%, 92.1\% and 84.1--89.3\% of the high tones of the reference. The oracle channel removes this bias at every rate (98.5--101.3\%).

\begin{table}[!htbp]
\caption{Controlled omissions, train50, mHuBERT-147, seed 0 unless stated. Error rates in \%. $^\dagger$: trained on one A100 GPU, the others on two T4 GPUs.}
\label{tab:synth}
\footnotesize\setlength{\tabcolsep}{3pt}
\begin{tabular}{@{}llrrrr@{}}
\toprule
$\bar r$ & Channel & SER & TER & agree TER & $H$ ratio\\
\midrule
0.1 & none & 20.27 & 6.74 & 4.77 & 0.964\\
    & learned, full & 21.08 & 7.00 & 4.83 & 0.965\\
    & oracle & 20.17 & 6.55 & 4.58 & 0.995\\
\midrule
0.2 & none (s.\ 0 / 1$^\dagger$) & 21.06 / 20.64 & 7.40 / 7.12 & 5.30 / 5.02 & 0.921 / 0.940\\
    & learned, full & 21.76 & 7.68 & 5.30 & 0.921\\
    & oracle (s.\ 0 / 1$^\dagger$) & 21.53 / 20.53 & 7.34 / 7.00 & 5.04 / 4.83 & 0.985 / 1.007\\
    & estimated, directional (s.\ 0 / 1$^\dagger$) & 20.52 / 20.50 & 6.86 / 7.03 & 4.80 / 4.85 & 0.985 / 0.997\\
\midrule
0.3 & none (seeds 0 / 1 / 2) & 23.10 / 21.89 / 22.78 & 9.19 / 8.18 / 8.76 & 6.60 / 5.90 / 6.21 & 0.841 / 0.893 / 0.862\\
    & oracle (seeds 0 / 1 / 2) & 21.18 / 21.27 / 21.54 & 7.26 / 7.40 / 7.40 & 5.13 / 5.08 / 5.34 & 1.000 / 1.013 / 0.995\\
    & learned, full & 22.70 & 8.99 & 6.63 & 0.846\\
    & learned, restricted, penalised & 22.73 & 8.93 & 6.64 & 0.851\\
    & learned, restr., no penalty (s.\ 0 / 1) & 21.61 / 21.73 & 7.51 / 7.53 & 5.34 / 5.37 & 0.987 / 0.999\\
    & estimated, directional (s.\ 0 / 1) & 21.58 / 21.81 & 7.51 / 7.52 & 5.20 / 5.23 & 0.979 / 0.979\\
    & estimated (symmetric) & 23.36 & 9.33 & 6.98 & 0.844\\
    & oracle, rate 0.15 & 21.51 & 7.67 & 5.26 & 0.930\\
    & oracle, rate 0.45 & 21.49 & 7.74 & 5.52 & 1.052\\
    & label smoothing & 22.78 & 8.72 & 6.25 & 0.877\\
    & estimated, revised (s.\ 0 / 1)$^\dagger$ & 20.87 / 20.49 & 7.24 / 7.11 & 4.98 / 4.99 & 0.995 / 0.992\\
    & generalised cross-entropy (s.\ 0 / 1)$^\dagger$ & 22.01 / 22.05 & 8.33 / 8.38 & 6.01 / 5.87 & 0.877 / 0.881\\
\bottomrule
\end{tabular}
\end{table}

\begin{figure}[!htbp]
\centering
\includegraphics[width=\linewidth]{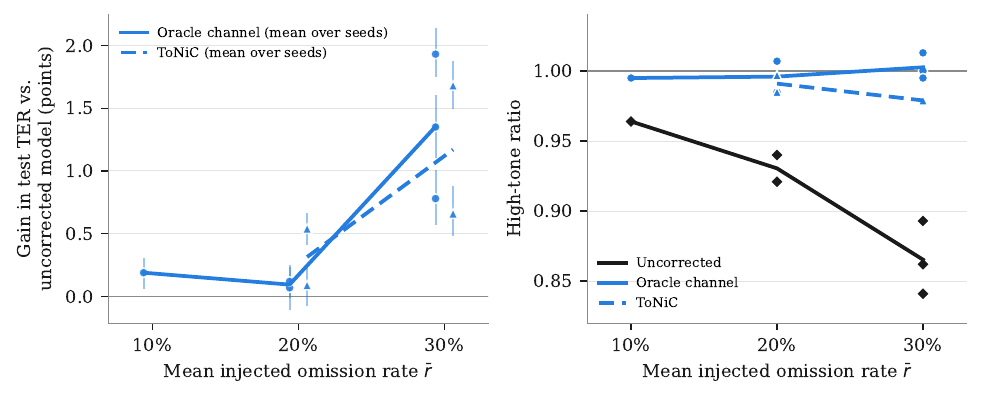}
\caption{Effect of the strength of the omission noise. Left: gain in test tone error rate over the uncorrected model of the same seed (points with 95\% paired bootstrap intervals, one per seed; lines: mean over seeds). Right: high-tone ratio on test\_unseen. ToNiC was trained at $\bar r=0.2$ and $0.3$. Systems of $\bar r=0.2$ with seed~1 were trained on one A100 GPU, the others on two T4 GPUs.}
\label{fig:rate}
\end{figure}

Whether removing the bias pays off in error rate depends on how strong it is. At $\bar r=0.3$, the oracle lowers the tone error rate for each of the three seeds, by 1.93 $[1.76, 2.13]$, 0.78 $[0.58, 1.00]$ and 1.35 $[1.11, 1.60]$ points, 1.35 points on average; the high-tone bias of the uncorrected models is large enough that restoring it outweighs the extra errors of a less conservative model. At lower rates the bias is smaller and so is the room for improvement (Table~\ref{tab:synth}): at $\bar r=0.2$ the oracle changes the tone error rate by $-0.07$ $[-0.23, +0.10]$ with seed~0 and $-0.12$ $[-0.24, -0.00]$ with seed~1, although it restores the high tones in both (98.5\% and 100.7\%, against 92.1\% and 94.0\% without correction). Figure~\ref{fig:rate} puts the three rates side by side. As the omission rate grows, the uncorrected models write fewer and fewer high tones (on average 96.4\%, 93.1\% and 86.5\% of the reference), while the oracle and ToNiC keep it between 97.9\% and 100.3\% on average at every rate; the gain in tone error rate grows accordingly, from 0.19 and 0.10 points for the oracle at 10\% and 20\% (0.32 for ToNiC at 20\%) to 1.35 points on average for the oracle and 1.17 for ToNiC at 30\%. The correction therefore pays most exactly where it is needed most: the stronger the omission noise, the larger the benefit. The full learned channel, whose rate shrinks to a fraction of a percent, stays close to the uncorrected model at every rate.

A correct channel also stabilises training outcomes: the three uncorrected models at $\bar r=0.3$ span 1.01 TER points, because the seed also draws the speaker omission rates, whereas the three oracle models span only 0.14 points. We therefore read single-seed comparisons against a yardstick of about one point.

\subsection{Channels Without the True Rate}\label{sec:resC}
\begin{figure}[!htbp]
\centering
\includegraphics[width=0.88\linewidth]{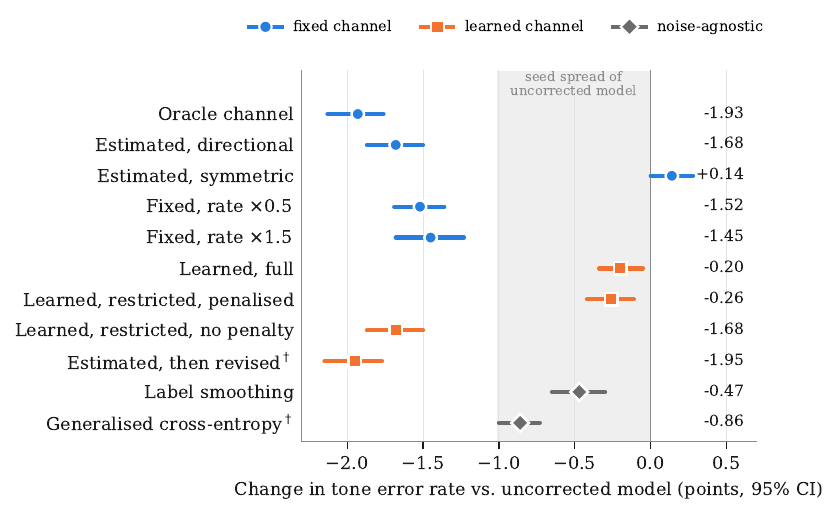}
\caption{Paired difference in tone error rate between each corrected system and the uncorrected model at $\bar r=0.3$ (seed~0), with 95\% speaker-cluster bootstrap intervals; negative values are improvements. The grey band spans the differences between uncorrected seeds~1--2 and seed~0, a yardstick for single-seed comparisons. Values on the right are the point estimates. $^\dagger$: trained on one A100 GPU, the other systems on two T4 GPUs.}
\label{fig:paired}
\end{figure}

\begin{figure}[!htbp]
\centering
\includegraphics[width=0.88\linewidth]{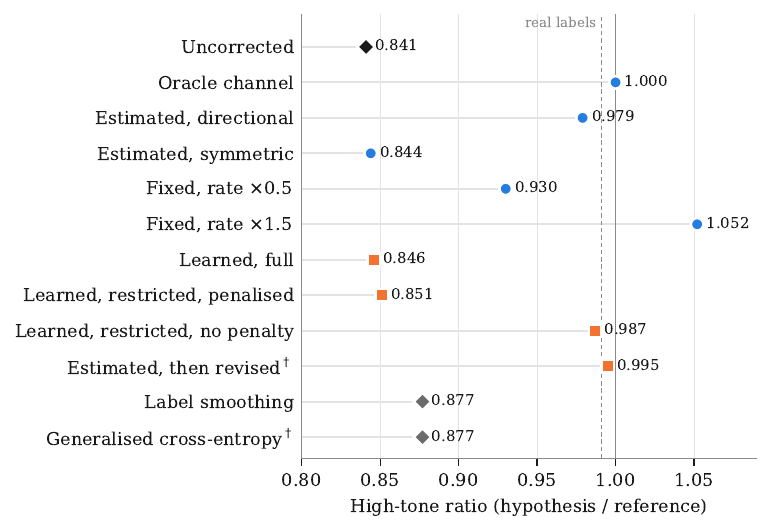}
\caption{High-tone ratio on test\_unseen at $\bar r=0.3$ (seed~0): number of acute marks in the hypotheses divided by the number in the references. The solid line marks the reference (1.0), the dashed line the uncorrected model trained on the real labels. Systems below the line under-mark high tones. $^\dagger$: trained on one A100 GPU.}
\label{fig:hratio}
\end{figure}

Each system is compared with the uncorrected model and with the oracle of the same seed; Figure~\ref{fig:paired} summarises the paired differences and Figure~\ref{fig:hratio} the high-tone ratios. The two figures show the same split, between channels that point in the direction of the noise and channels that do not. The directional estimate, the unpenalised restricted channel, the revised channel and generalised cross-entropy were also trained with seed~1.

\paragraph{Estimated channel.} The directional estimate ($\hat r = 0.265$ for a realised rate of 0.298 on train50) lowers the tone error rate by 1.68 points $[1.50, 1.87]$ and recovers the high-tone marking (97.9\%). It remains 0.25 points $[0.11, 0.39]$ behind the oracle, consistent with its 10\% underestimate of the rate. With seed~1, whose noise realisation omits fewer high tones (realised rate 0.283), the estimate is $\hat r = 0.241$; the estimated channel lowers the tone error rate by 0.66 points $[0.49, 0.87]$ against the uncorrected model of the same seed, restores the high tones (97.9\%), and is no longer distinguishable from the oracle ($+0.12$ $[-0.03, +0.27]$). With this seed the gain is concentrated on tones, the syllable error rate staying within its interval. At $\bar r=0.2$ the estimated channel lowers the tone error rate by 0.54 points $[0.42, 0.66]$ with seed~0, more than the oracle of the same seed. This gain is not reproduced with seed~1: $-0.09$ $[-0.25, +0.07]$ against the uncorrected model and $+0.03$ $[-0.09, +0.17]$ against the oracle, while the high tones are restored (99.7\%). At this rate the estimated channel matches the oracle in both seeds; the larger gain of seed~0 should not be read as a general effect. The directional form of the estimator is essential: the symmetric estimate, whose channel is nearly symmetric between \ttone{h} and \ttone{u}, does not tell the model which way to correct and is 1.82 points $[1.64, 2.02]$ behind the directional one.

\begin{figure}[!htbp]
\centering
\includegraphics[width=0.78\linewidth]{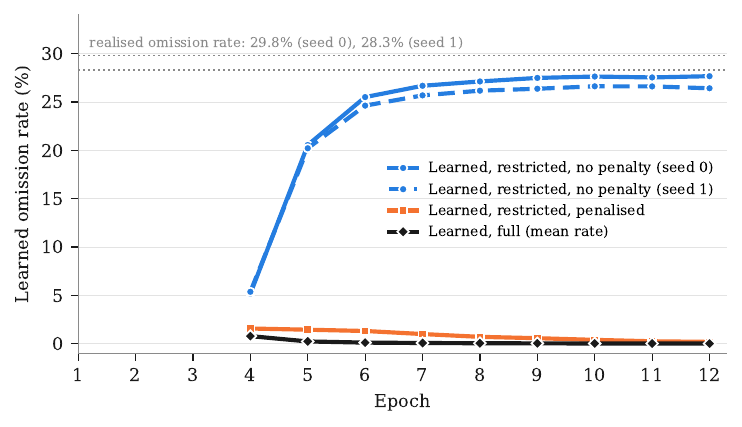}
\caption{Learned omission rate at the end of each epoch, $\bar r=0.3$. The channel is held at its initial value during the first 2,000 updates, so the rate is logged from epoch~4. For the full channel the curve is its mean noise rate over all tones. Dotted lines: realised omission rates of the training labels. Values are those logged during training; the speaker averages at the selected checkpoint quoted in the text differ from the last point by less than 0.5 percentage points.}
\label{fig:eps}
\end{figure}

\paragraph{Dynamics of the learned rate.} Figure~\ref{fig:eps} shows how the two parameterisations reach such different ends. Without the penalty, the restricted rate leaves its initial value as soon as the channel is released and climbs to about 20\% within one epoch (5.2\% to 20.6\% with seed~0, 5.4\% to 20.2\% with seed~1); it is within two points of its final value by epoch~7 and then flat, in both seeds, a little below the realised rate. With the penalty, the same parameter never moves towards the noise: it decreases at every epoch, from 1.6\% at epoch~4 to 0.2\% at epoch~12, and the full channel does the same from 0.8\% to 0.02\%. The collapse is therefore not a late overfitting effect that early stopping could avoid: the penalised rate is smallest at every epoch at which the channel is active, as the invariance argument of Section~\ref{sec:collapse} predicts once the model can absorb the noise itself.

\paragraph{Learned channel, restricted.} With the least-noise penalty, the single omission rate shrinks like the full channel (0.17\%). Without the penalty, the same parameterisation learns a rate of 27.5\%, close to the realised 29.8\%, lowers the tone error rate by 1.68 points $[1.50, 1.87]$, restores the high tones (98.7\%), and is 1.42 points $[1.22, 1.63]$ better than its penalised twin. It matches the estimated channel and, like it, stays 0.25 points $[0.13, 0.39]$ behind the oracle. With seed~1 it learns 26.0\% for a realised 28.3\%, lowers the tone error rate by 0.65 points $[0.42, 0.90]$ against the uncorrected model of the same seed, writes 99.9\% of the reference high tones, and is again indistinguishable from the oracle ($+0.13$ $[-0.01, +0.27]$). This is the behaviour predicted in Section~\ref{sec:collapse}: removing the term that exploits the invariance, and restricting the family to the form of the noise, is enough for the likelihood to locate the channel.

\begin{figure}[!htbp]
\centering
\includegraphics[width=\linewidth]{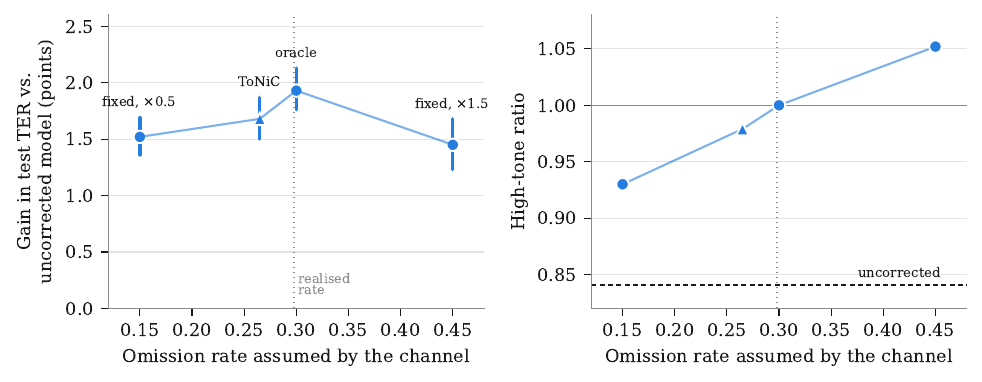}
\caption{Robustness to the omission rate assumed by the channel, $\bar r=0.3$, seed~0. Left: gain in test tone error rate over the uncorrected model, with 95\% paired bootstrap intervals. Right: high-tone ratio. The fixed channels use half, 0.88 times (ToNiC, $\hat r=0.265$), one and 1.5 times the injected mean rate; the dotted line marks the realised rate on train50 (0.298).}
\label{fig:misrate}
\end{figure}

\paragraph{Misspecified rate.} Fixing the rate at half or 1.5 times its true value keeps most of the gain: $-1.52$ $[-1.69, -1.36]$ and $-1.45$ $[-1.68, -1.23]$ TER points against the uncorrected model, 0.41 and 0.48 points behind the oracle. The high-tone ratio moves with the error on the rate, from under-correction (93.0\% at 0.15) to over-correction (105.2\% at 0.45), on either side of the oracle's 100.0\%. Figure~\ref{fig:misrate} shows the whole curve: between half and 1.5 times the true rate, the gain never falls below 1.45 points, 75\% of the oracle's, and ToNiC, whose estimate lies just below the true rate, keeps 87\% of it (1.68 against 1.93 points), while the high-tone ratio moves smoothly and monotonically with the assumed rate. A rough estimate of the omission rate is therefore enough, and an error in either direction degrades the gain gracefully rather than abruptly.

\begin{figure}[!htbp]
\centering
\includegraphics[width=\linewidth]{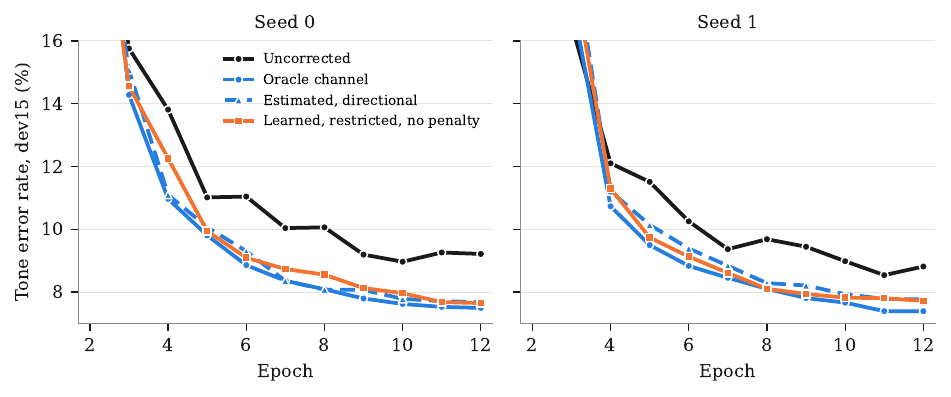}
\caption{Tone error rate on the development set (dev15, real labels) at the end of each epoch, $\bar r=0.3$, for the two seeds trained with the estimated and learned channels. Epoch~1 is omitted: the encoder is frozen for its first 1,000 updates and the models still output almost no syllables (100\% syllable error), so no tone error rate is defined. Epoch~2, above 23\% for every system, is cut off. The checkpoint with the lowest development error is the one evaluated on test\_unseen.}
\label{fig:dev}
\end{figure}

\paragraph{Training curves.} Figure~\ref{fig:dev} shows where the gains come from during training. With both seeds, the three corrected systems separate from the uncorrected one from epoch~4 on and stay together until the end: at the last epoch, their development tone error rates are 7.49, 7.68 and 7.65\% (oracle, estimated, learned) against 9.21\% with seed~0, and 7.39, 7.77 and 7.72\% against 8.81\% with seed~1. The corrected curves never increase from one epoch to the next, whereas the uncorrected one rises at three of the ten epoch-to-epoch steps shown with seed~0 and two with seed~1. This is consistent with the uncorrected model being pulled back and forth by the omitted high tones of its labels, which the channel explains away for the corrected ones. The uncorrected curves of the two seeds differ by 0.4 points at the last epoch and by 1.7 points at epoch~4, which also illustrates the seed-to-seed variation of the uncorrected models discussed in Section~\ref{sec:resB}.

\paragraph{Revising the estimated channel.} Letting the network adjust the estimated channel during training improves on the fixed estimate in both seeds, by 0.27 $[0.13, 0.42]$ and 0.40 $[0.26, 0.55]$ TER points and by 0.71 and 1.32 SER points. Against the uncorrected model it lowers the tone error rate by 1.95 $[1.77, 2.15]$ and 1.06 $[0.89, 1.27]$ points; it matches the oracle with seed~0 ($-0.02$ $[-0.18, +0.12]$) and is 0.29 points better with seed~1 ($[-0.40, -0.16]$), and its high-tone ratios are 0.995 and 0.992. The revised matrices, saved at the end of training, show where the change comes from. The \ttone{h}$\to$\ttone{u} entry hardly moves (0.277 to 0.278 with seed~0, 0.253 to 0.269 with seed~1), whereas the revision removes the small entries from \ttone{u} to the other tones, raises \ttone{l}$\to$\ttone{u} from 0.013 to 0.06, and lowers the diagonal entry of the falling tone from 0.98 to 0.89 and 0.84. None of these entries was injected: they describe either confusions that the model makes on its own or natural confusions that the repeated transcriptions underestimate, and our data cannot tell the two apart. The oracle is the mean injected channel, not the best channel for every speaker, which leaves room for a revised one to do better. The revision is therefore a complement to ToNiC rather than a competitor: it starts from a channel whose direction is right, which ToNiC supplies without clean data, and leaves its \ttone{h}$\to$\ttone{u} entry essentially unchanged. These runs were trained on the A100 and the fixed estimate on the T4s; the gains over the fixed estimate exceed both the hardware check of Section~\ref{sec:setup} and the seed gap on real labels.

\paragraph{Generalised cross-entropy.} The robust loss does not remove the bias. Its models write 87.7\% and 88.1\% of the reference high tones, as few as the uncorrected ones (84.1--89.3\%), and their tone error rates (8.33\% and 8.38\%) are 0.82 $[0.62, 1.03]$ and 0.86 $[0.70, 1.02]$ points above those of the estimated channel. Against the uncorrected model of the same seed the difference changes sign, $-0.86$ $[-1.00, -0.73]$ with seed~0 and $+0.20$ $[+0.03, +0.37]$ with seed~1: generalised cross-entropy lands near 8.35\% for both noise realisations, whereas the uncorrected models span 8.18--9.19\%, so its gain with seed~0 reflects the weak uncorrected model of that seed rather than a correction. Down-weighting unlikely labels treats an omitted high tone like any other hard example; it does not tell the model which way the labels are wrong.

\paragraph{Label smoothing.} Uniform label smoothing, which regularises the model without knowing which way the labels are wrong, lowers the tone error rate by 0.47 points $[0.30, 0.65]$, about a quarter of the gain of the directional estimate.

\begin{figure}[!htbp]
\centering
\includegraphics[width=\linewidth]{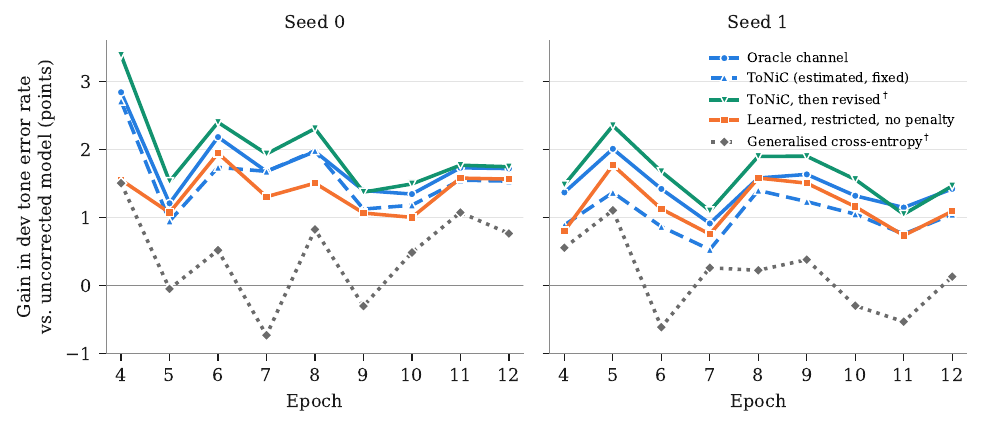}
\caption{Gain in tone error rate on the development set (dev15, released labels) over the uncorrected model of the same seed, at the end of each epoch, $\bar r=0.3$; positive values are improvements. The channels and generalised cross-entropy are switched on after 2,000 updates, during epoch~4, from which the curves start. $^\dagger$: trained on one A100 GPU, the uncorrected models and the other systems on two T4 GPUs.}
\label{fig:gain}
\end{figure}

\paragraph{Gains across training.} Figure~\ref{fig:gain} follows the gain of each system over the uncorrected model of the same seed, epoch by epoch, on the development set, whose labels are the released ones and carry no injected noise. It shows that the benefit of a correctly oriented channel is immediate and lasting. From epoch~4, when the channel is switched on, to the last epoch, the oracle, ToNiC, the revised channel and the unpenalised restricted channel improve on the uncorrected model at every one of the nine epochs, in both seeds: 72 epoch-level comparisons out of 72. ToNiC gains 1.61 points on average over these epochs with seed~0 and 1.02 with seed~1, never less than 0.95 and 0.53 points, and keeps 90\% and 71\% of the average gain of the oracle without knowing the noise rate. The revised channel gains 2.00 and 1.61 points on average, more than the oracle in both seeds (1.79 and 1.43). The gains do not fade as training proceeds: at the last epoch ToNiC is still 1.54 and 1.05 points ahead, which shows that the correction is not a transient effect that more epochs or early stopping would reproduce. Generalised cross-entropy behaves differently: its gain averages 0.45 and 0.13 points, changes sign from one epoch to the next and is negative at three of the nine epochs in each seed, as expected from a loss that bounds the influence of every unlikely label instead of explaining the omitted high tones.

\begin{figure}[!htbp]
\centering
\includegraphics[width=0.9\linewidth]{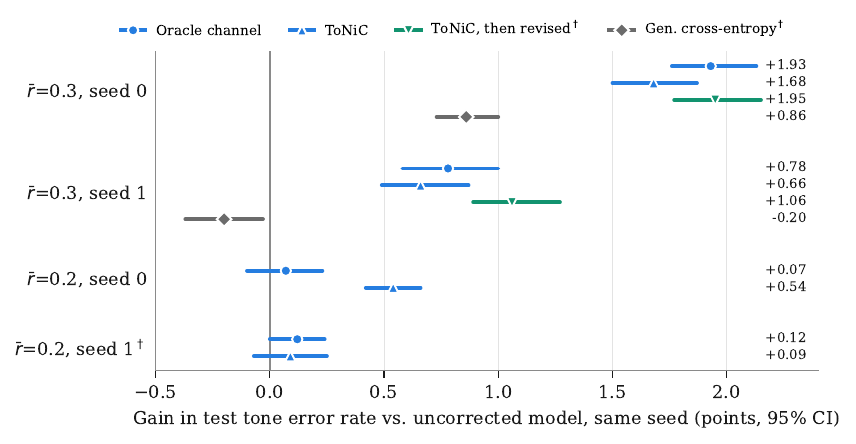}
\caption{Gain in tone error rate on test\_unseen over the uncorrected model of the same seed, with 95\% paired speaker-cluster bootstrap intervals, for the two omission rates and two seeds trained with the channel-based systems; positive values are improvements. The revised channel and generalised cross-entropy were trained at $\bar r=0.3$ only. $^\dagger$: trained on one A100 GPU (for $\bar r=0.2$ with seed~1, all three systems of the comparison).}
\label{fig:summary}
\end{figure}

\paragraph{Gains across settings.} Figure~\ref{fig:summary} gathers the test gains of the channel-based systems in the four settings with two seeds. At $\bar r=0.3$, the oracle, ToNiC and the revised channel improve the tone error rate in both noise realisations, with every interval above zero; the revised channel gives the largest gains (1.95 and 1.06 points) and ToNiC follows the oracle closely (1.68 against 1.93, and 0.66 against 0.78). The size of the gain follows the strength of the noise: at $\bar r=0.2$, where uncorrected models are less biased, the gains are smaller for every channel, including the oracle (0.07 and 0.12 points), and ToNiC gains 0.54 points with seed~0 and 0.09 with seed~1. Across the four settings, ToNiC is never worse than the uncorrected model, and its gain is clear in three of them, both realisations at $\bar r=0.3$ and seed~0 at $\bar r=0.2$; in the fourth, the oracle itself gains only 0.12 points. This is the behaviour expected from a correction that is safe to switch on: it helps where the noise has biased the model and costs nothing elsewhere.

\subsection{Comparison With Published Fongbe Systems}\label{sec:resD}
Published Fongbe results cannot be ranked against ours, for three reasons. They use other test sets: the ALFFA test set~\cite{adjovi2026speech}, or the private test set of FonBench~\cite{laleye2026fonbench}, 6{,}382 utterances (13.97~h, 60 speakers) of image descriptions spoken in Fon, whereas the recordings of JML-fon-speech-v1 were made from written prompts. They use other text normalisations and word error rates computed with tones, while we score toned syllables. And the strongest systems add continued pre-training on Fon audio, an $n$-gram language model or system combination, none of which we use. For context only: on FonBench, systems trained on JML data reach 16.3--17.0\% WER with greedy decoding for 0.6--1B-parameter encoders and 21.0\% for a 95M-parameter AfriHuBERT model, a continuation of the pre-training of mHuBERT-147 adapted to Fon; the best entry, a combination of five systems, reaches 13.59\%~\cite{laleye2026fonbench}. Our greedy WER on test\_unseen is 27.4\% for mHuBERT-147, 23.0\% for XLS-R and 22.3\% for MMS-300M, on a different test set and without any of these additions.

Two points of the comparison bear on this work. FonBench estimates tone recovery from two aggregate word error rates, with and without tones, and lists an alignment-level tone error rate as future work~\cite{laleye2026fonbench}; the TER used here, computed over segmentally matched syllables, is such a measure, and we report it with speaker-level confidence intervals, which the leaderboard does not yet provide. FonBench also finds that systems trained on JML data recover about 90\% of tones while models trained on corpora with little tone annotation recover almost none~\cite{laleye2026fonbench}: tone is learned when the labels carry it. Our controlled experiments add the complementary observation that, when the labels carry tone inconsistently, the model learns the inconsistency too, and a channel estimated from repeated transcriptions removes most of it. At the time of writing, the FonBench leaderboard no longer accepts submissions; the XLS-R model of Table~\ref{tab:real} is released in the standard Transformers format (see Data and Code Availability), so that it can be evaluated on that benchmark if submissions reopen.
\section{Discussion}\label{sec:discussion}

\paragraph{When correction pays.} The two halves of our results draw a clear boundary. With the labels as released, whose natural channel omits about 2\% of high tones per transcription ($\hat\varepsilon = 1.97\%$, \ttone{h}$\to$\ttone{u} entry 0.018), no correction moves the tone error rate outside the range of the uncorrected seeds, and every uncorrected model already writes 99\% of the reference high tones. With injected omissions, the benefit of a correct channel grows with the rate: small at $\bar r=0.1$ ($-0.19$ points), marginal at $\bar r=0.2$ in two seeds ($-0.07$ and $-0.12$), and large at $\bar r=0.3$, where the oracle wins for each of three seeds (0.78 to 1.93 points). Correction pays when the noise is strong enough and one-directional enough to move the model's decisions, not merely its probabilities. A cheap way to see whether this is the case is the high-tone ratio of an uncorrected model on held-out data: it was 0.99 on the real labels and fell to 0.84--0.89 at $\bar r=0.3$. On a new corpus, a ratio well below one, together with an asymmetric disagreement pattern between repeated transcriptions, is the signal that correction is worth its cost; a ratio near one says that the model has already averaged the noise away.

\paragraph{Direction matters more than magnitude.} The channels that help share one property: their off-diagonal mass points from \ttone{h} to \ttone{u}, as the noise does. A rate wrong by a factor of two in either direction keeps most of the gain ($-1.52$ and $-1.45$ points), and the high-tone ratio follows the error on the rate, from 0.930 to 1.052 around the oracle's 1.000. The symmetric estimate, in contrast, has an \ttone{h}$\to$\ttone{u} entry of 0.075 and does nothing, because an equal \ttone{u}$\to$\ttone{h} entry cancels it: the model is told that a written \ttone{u} may hide an \ttone{h} and that a written \ttone{h} may hide a \ttone{u} with nearly the same probability, which gives it no reason to write more high tones. Agreement-based estimators of this kind are natural when transcribers are exchangeable and errors are substitutions; omissions are neither symmetric nor substitutions, and the estimator has to say so. Generalised cross-entropy fails for the same reason from the other side: it is robust to unlikely labels in general, carries no direction, and leaves the under-marking in place (88\% of the high tones). The practical consequence is that a rough but correctly oriented channel is better than an accurate estimate of the wrong quantity or a robust loss that ignores the direction of the noise.

\paragraph{Fixed versus learned channels.} Learning the channel fails for a reason that has nothing to do with the amount of data: a fully fine-tuned encoder can reproduce the noisy label distribution on its own, so the likelihood does not identify the channel, and the least-noise penalty then selects the identity (Section~\ref{sec:collapse}). Removing the penalty and restricting the channel to a single \ttone{h}$\to$\ttone{u} rate is enough, in our setting, for the likelihood to recover the rate (27.5\% and 26.0\% for realised rates of 29.8\% and 28.3\%), and the restricted learned channel then matches the estimated one in both seeds. We nevertheless prefer the fixed estimate as the default of ToNiC. It depends only on the labels, so it cannot drift with the network; it can be inspected before any GPU time is spent; and it does not rely on a parameterisation that happens to match the injected noise exactly. The restricted learned channel worked because the family contained the true channel and nothing else; we did not test it under a mismatch between the two, and we do not recommend it without such a test. Revising the fixed estimate is a different matter: the revised channel starts from the estimate, carries no least-noise penalty, and keeps the estimated \ttone{h}$\to$\ttone{u} entry; it improved on the fixed estimate in both seeds and reached the oracle. It is the natural extension of ToNiC when GPU time allows, with the caveat that the entries it adds cannot be interpreted as noise without clean labels.

\begin{figure}[!htbp]
\centering
\includegraphics[width=\linewidth]{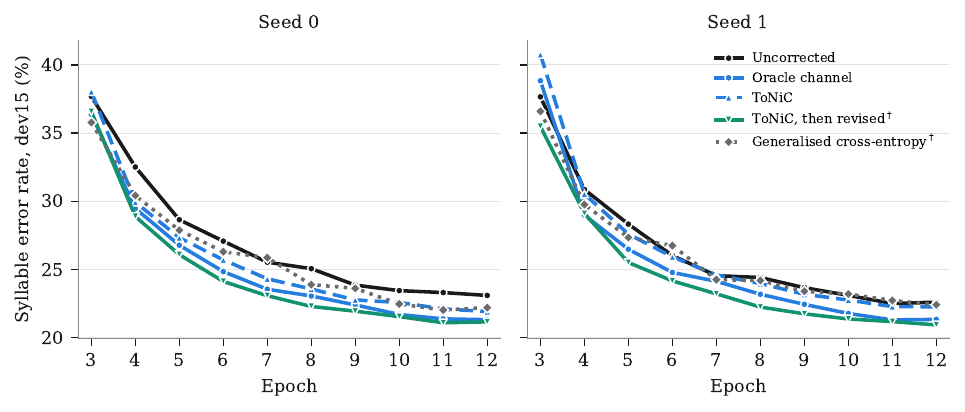}
\caption{Syllable error rate on the development set (dev15, released labels) at the end of each epoch, $\bar r=0.3$. Epochs~1--2 are omitted (syllable error above 45\%). $^\dagger$: trained on one A100 GPU, the other systems on two T4 GPUs.}
\label{fig:devser}
\end{figure}

\paragraph{Tones and syllables.} Correction acts on the tonal tier, and its effect shows first on the tone error rate; the syllable error rate follows when the tone gain is large. Figure~\ref{fig:devser} shows this during training. From epoch~4 to the last epoch, the oracle and the revised channel have a lower development syllable error rate than the uncorrected model at every epoch in both seeds, and ToNiC at every epoch with seed~0 and at eight of nine with seed~1; at the last epoch, ToNiC reaches 21.90\% against 23.08\% with seed~0, and the revised channel 21.15\% and 20.92\% against 23.08\% and 22.59\%. With seed~1, whose noise realisation is milder, the syllable gain of ToNiC is small (0.34 points at the last epoch), in line with its test result, while that of the revised channel remains above one point. A correction designed for tones thus also yields cleaner syllables, without any change to the segmental part of the model; an error analysis by syllable type would show where the rest of the gain goes.

\paragraph{Noisy references.} The same noise that corrupts the training labels is present in the test references. A model that writes a high tone that the transcriber omitted is counted wrong, so on real labels the measured benefit of any correction is biased towards zero, and over-correction is partly hidden. Our controlled experiments avoid this, since only the training labels are corrupted. On real data, scoring against references checked by a second, careful transcription is the way to measure tone recovery without this bias.

\paragraph{A recipe for other tonal languages.} The procedure transfers to any language whose orthography marks tone on a separable tier and whose corpus contains, or can be given, a subset of texts transcribed more than once. (i)~Align repeated transcriptions on their segments and count tone confusions; (ii)~inspect the asymmetry of the confusions and the high-tone ratio of a baseline; (iii)~if the noise is weak, train without correction; if it is strong and directional, estimate the channel with an estimator that matches the direction of the noise, fix it, and train with forward correction on the tonal tier. The cost is the repeated transcriptions: here they came with the corpus (1,759 repeated texts in the training portion), and we have not measured how few are enough; the offline check of Section~\ref{sec:estimation} suggests that the estimate is already within about 10\% of the realised rate with this number.

\section{Limitations}\label{sec:limits}
The study uses one corpus of read speech in one language, and the strong noise under which correction pays is injected; it follows the dominant error of the corpus, but real noise may mix omissions with substitutions and depend on context. The estimator assumes that the transcriptions it compares err independently and that the speakers of the repeated texts are representative of the others; Section~\ref{sec:estimation} quantifies the first effect. All systems use greedy decoding without a language model, most comparisons rest on one or two seeds, eleven runs were trained on different hardware from the others, the test references carry the natural noise of the corpus, and the comparison with published Fongbe systems is qualitative.

\section{Conclusion}\label{sec:conclusion}
Tone marks are the least reliable part of Fongbe transcriptions, and their errors are not random: written high tones go missing. We studied forward correction of this noise in fully fine-tuned self-supervised recognisers and found that where the channel comes from decides whether correction works. Learned jointly with the model under the usual least-noise penalty, the channel collapses to the identity, because a flexible model can explain noisy labels without it. Fixed before training from repeated transcriptions with a directional estimator, which is what we call ToNiC, it recovers most of the gain of the true channel, cancels the under-marking of high tones, and needs neither clean labels nor the true noise rate; a channel with the right direction and a rate wrong by a factor of two does almost as well, while a symmetric estimate does nothing. Revised during training, the estimated channel reaches the level of the true one, whereas a robust loss that ignores the direction of the noise does not correct the under-marking. On the labels as released, whose natural noise is about 2\%, no correction is needed, and the high-tone ratio of a baseline is a simple test of whether a corpus needs it. Two directions follow. The first is to apply ToNiC to other tonal languages whose orthography marks tone with diacritics and whose corpora contain repeated transcriptions, beginning with languages related to Fongbe, such as the other Gbe languages and Yor\`ub\'a, whose tone marks are also often missing from written text~\cite{orife2018attentive}, and continuing with languages whose tone errors may not follow the same direction. These experiments will show how the method behaves when the natural noise is strong rather than injected, when omissions are mixed with substitutions, and when the number of repeated transcriptions is small; they will also test whether the high-tone ratio, or its analogue for the dominant tone of each language, remains a reliable signal of when correction is needed. The second is to evaluate ToNiC with language-model decoding and against references re-transcribed for evaluation, which would measure tone recovery free of the noise of the references themselves.

\section*{Data and Code Availability}

\emph{Code.} Training, evaluation and analysis code, the speaker-disjoint splits with their SHA-256 sums, and the run plan: \url{https://github.com/mikaelmousse/tonic-fongbe-gpu} (MIT licence).

\emph{Runs.} The 29 Kaggle runs were executed in public notebooks, whose code, inputs, outputs and full logs can be inspected: data preparation (\url{https://www.kaggle.com/code/mousseangemikal/00-prepare-data}), pilot (\url{https://www.kaggle.com/code/mousseangemikal/01-pilot}), training (\url{https://www.kaggle.com/code/mousseangemikal/02-train}, one version per session), report (\url{https://www.kaggle.com/code/mousseangemikal/03-report}), conversion of the XLS-R checkpoint to the Transformers format (\url{https://www.kaggle.com/code/mousseangemikal/04-export-hf}) and check of the published model (\url{https://www.kaggle.com/code/mousseangemikal/05-check-hf}). The eleven A100 runs were executed with \texttt{colab/colab\_train.ipynb}; their configurations, per-epoch logs, training logs, scores and test hypotheses are in \texttt{results/colab\_runs/} of the repository.

\emph{Model.} The XLS-R model trained on the released labels (Section~\ref{sec:resA}) is available at \url{https://huggingface.co/mikaelmousse/fongbe-asr-xlsr300m-tones} (Apache-2.0). Loaded from the hub with the standard Transformers classes, it reproduces, character for character, the hypotheses scored in this article on 40 randomly drawn utterances of test\_unseen.

\emph{Corpus.} JML-fon-speech-v1 (CC-BY-4.0), \url{https://huggingface.co/datasets/JaimeMaLangue/JML-fon-speech-v1}.

\bibliographystyle{unsrtnat}
\bibliography{references}

\appendix
\sloppy
\section{Reproducibility Details}\label{app:repro}

\subsection{Public Resources}
Table~\ref{tab:resources} lists the resources released with this article. All of them are public and can be used without an account, except that running the notebooks on GPUs requires a free Kaggle account with a verified phone number.

\begin{table}[h]
\caption{Public resources of this study.}
\label{tab:resources}
\small
\begin{tabular}{@{}>{\raggedright\arraybackslash}p{0.27\linewidth}>{\raggedright\arraybackslash}p{0.67\linewidth}@{}}
\toprule
Resource & Content\\
\midrule
GitHub repository \texttt{mikaelmousse/ tonic-fongbe-gpu} & Text normalisation and syllabification (\texttt{preprocessing/}), split construction and the identifiers and SHA-256 sums of every split (\texttt{data/splits\_ids/}), model and channels (\texttt{models/finetune\_model.py}), training (\texttt{training/finetune.py}), channel estimation (\texttt{training/noise\_estimation.py}), scoring and statistics (\texttt{evaluation/}), run plan (\texttt{kaggle/run\_plan.py}) and the result files used in this article (\texttt{results/}).\\
Kaggle notebook \texttt{00\_prepare\_data} & Downloads the corpus archive by archive, checks every SHA-256 sum, rebuilds and verifies the splits, and packs the audio into shards with a random-access index.\\
Kaggle notebook \texttt{01\_pilot} & Measures speed and memory on the two GPUs before the runs.\\
Kaggle notebook \texttt{02\_train} & Runs the identifiers listed in its first cell; one version per GPU session, each with its full log and outputs (checkpoints, logs, hypotheses, scores).\\
Kaggle notebook \texttt{03\_report} & Per-run tables with bootstrap intervals and paired differences, on CPU.\\
Kaggle notebooks \texttt{04\_export\_hf}, \texttt{05\_check\_hf} & Conversion of the XLS-R checkpoint to the Transformers format, and check that the published model reproduces the scored hypotheses.\\
Hugging Face model \texttt{mikaelmousse/ fongbe-asr-xlsr300m-tones} & XLS-R model trained on the released labels, with tokenizer, feature extractor and model card.\\
Corpus JML-fon-speech-v1 & Audio and transcriptions (CC-BY-4.0), downloaded by the notebooks and never redistributed.\\
\bottomrule
\end{tabular}
\end{table}

\subsection{From the Corpus to the Tables}
\begin{enumerate}
\item \emph{Data.} Run \texttt{00\_prepare\_data}. It fails if a corpus archive or a split does not match its published SHA-256 sum.
\item \emph{Training.} Add the output of \texttt{00\_prepare\_data} as input of \texttt{02\_train}, put the run identifiers in its first cell and run it on two T4 GPUs; from the second session on, also add the output of its previous version, so that finished runs are carried over and interrupted runs resume from their last checkpoint. The identifiers of each table and figure are given in Table~\ref{tab:runs}. The A100 runs use \texttt{colab/colab\_train.ipynb} instead, which rebuilds the same data, takes the same identifiers, doubles the bucket size on a single GPU and copies the light outputs of each run to Google Drive; any of the identifiers can be given to either notebook.
\item \emph{Scores and statistics.} Each run folder contains \texttt{results.json} (scores of the selected checkpoint), \texttt{log.csv} (per-epoch development scores and learned noise rate) and \texttt{hyp\_*.csv} (reference and hypothesis of every test utterance). \texttt{evaluation/paired\_journal.py} recomputes all paired bootstrap differences from the hypothesis files, \texttt{evaluation/high\_tone\_ratio.py} the high-tone ratios, \texttt{evaluation/estimation\_uncertainty.py} Table~\ref{tab:est}, and \texttt{evaluation/journal\_figures.py} the figures.
\item \emph{Published model.} \texttt{04\_export\_hf} converts the checkpoint of \texttt{C\_xlsr\_base}, and \texttt{05\_check\_hf} reloads it from the Hub and compares its transcriptions with the scored ones.
\end{enumerate}

\begin{table}[h]
\caption{Run identifiers behind each table and figure. \texttt{s1}, \texttt{s2}: seeds 1 and 2; seed 0 has no suffix in blocks B and C. Trained on the A100: \texttt{A\_base\_s2}, \texttt{A\_tonic\_s2}, \texttt{A\_fixedT\_s1}, \texttt{C\_mms\_base}, \texttt{B\_inj20\_\{base,oracleT,estT\}\_s1} and the four \texttt{estTrev} and \texttt{gce} runs.}
\label{tab:runs}
\small
\begin{tabular}{@{}>{\raggedright\arraybackslash}p{0.26\linewidth}>{\raggedright\arraybackslash}p{0.68\linewidth}@{}}
\toprule
Item & Runs\\
\midrule
Table~\ref{tab:real} & \texttt{A\_base\_s\{0,1,2\}}, \texttt{A\_tonic\_s\{0,1,2\}}, \texttt{A\_fixedT\_s\{0,1\}}, \texttt{C\_xlsr\_base}, \texttt{C\_mms\_base}\\
Table~\ref{tab:synth} & \texttt{B\_inj\{10,20,30\}\_\{base,tonic,oracleT\}};\newline \texttt{B\_inj20\_estT};\newline \texttt{B\_inj30\_\{base,oracleT\}\_s\{1,2\}};\newline \texttt{B\_inj30\_\{learnHU,learnHU\_nopen,} \texttt{estT,estTsym,misT15,misT45,ls\}};\newline \texttt{B\_inj30\_\{estT,learnHU\_nopen\}\_s1};\newline \texttt{B\_inj20\_\{base,oracleT,estT\}\_s1};\newline \texttt{B\_inj30\_\{estTrev,gce\}}, \texttt{B\_inj30\_\{estTrev,gce\}\_s1}\\
Table~\ref{tab:paired}, Figures~\ref{fig:paired} and~\ref{fig:hratio} & the runs of Tables~\ref{tab:real} and~\ref{tab:synth}, through \texttt{results/paired\_journal.json} and \texttt{results/high\_tone\_ratio.json}\\
Figure~\ref{fig:eps} & \texttt{log.csv} of \texttt{B\_inj30\_\{tonic,learnHU,learnHU\_nopen\}} and \texttt{B\_inj30\_learnHU\_nopen\_s1}\\
Figure~\ref{fig:dev} & \texttt{log.csv} of \texttt{B\_inj30\_\{base,oracleT,} \texttt{estT,learnHU\_nopen\}} and of the same systems with \texttt{\_s1}\\
Figure~\ref{fig:gain} & \texttt{log.csv} of \texttt{B\_inj30\_\{base,oracleT,estT,} \texttt{estTrev,learnHU\_nopen,gce\}} and of the same systems with \texttt{\_s1}\\
Figure~\ref{fig:summary} & \texttt{results/paired\_journal.json}\\
Figures~\ref{fig:rate} and~\ref{fig:misrate} & \texttt{results/paired\_journal.json}, \texttt{results/high\_tone\_ratio.json}\\
Figure~\ref{fig:devser} & \texttt{log.csv} of \texttt{B\_inj30\_\{base,oracleT,estT,} \texttt{estTrev,gce\}} and of the same systems with \texttt{\_s1}\\
Figure~\ref{fig:est} & no training run: \texttt{results/estimation\_uncertainty.json}\\
Table~\ref{tab:est} & no training run: repeated texts of the training portion\\
\bottomrule
\end{tabular}
\end{table}

\subsection{Hyper-Parameters}
Table~\ref{tab:hparams} collects every setting that differs from the defaults of \texttt{training/finetune.py}, or that a reader would need to re-implement the method elsewhere.

\begin{table}[h]
\caption{Hyper-parameters of all runs.}
\label{tab:hparams}
\small
\begin{tabular}{@{}>{\raggedright\arraybackslash}p{0.42\linewidth}>{\raggedright\arraybackslash}p{0.52\linewidth}@{}}
\toprule
Setting & Value\\
\midrule
Output units & 59 CTC symbols (blank, word boundary, 22 consonants, 7 vowels $\times$ 5 tones), NFD text\\
Fine-tuned layers & all transformer layers; convolutional front end frozen\\
Optimiser (network) & AdamW, weight decay 0.01; learning rate $5\cdot10^{-5}$ (encoder), $10^{-3}$ (output layer)\\
Schedule & linear warm-up over 10\% of the steps, then linear decay to 0; encoder frozen for the first 1,000 steps\\
Regularisation & time masking 0.05, layer drop 0.05\\
Batches & length-sorted buckets of at most 160~s of padded audio per GPU (mHuBERT-147), 100~s with gradient checkpointing (XLS-R, MMS); 2 T4 GPUs, data parallel, fp16; on one A100, buckets twice as large\\
Epochs & 8 (train100), 12 (train50)\\
Checkpoint selection & lowest syllable error rate on dev15\\
Decoding & greedy, no language model\\
Channel warm-up & identity for the first 2,000 steps, for every corrected system\\
Learned channels & separate Adam, learning rate $10^{-2}$; $\varepsilon_{\max}=0.3$ (real labels), $0.7$ (synthetic); $\lambda_\varepsilon=0.02$, $\lambda_b=10^{-3}$ (full); $\lambda_\varepsilon\in\{0.02,0\}$ (restricted); initialisation at $\hat\varepsilon$ and $\log\hat Q$\\
Fixed channels & $T_{\mathrm{nat}}$ (Eq.~\eqref{eq:tnat}); oracle $T_{\mathrm{nat}}T_{\bar r}$; misspecified rates 0.15 and 0.45; estimated $T_{\mathrm{nat}}T_{\hat r}$ (Algorithm~\ref{alg:est}), computed once before training\\
Label smoothing & weight 0.1, uniform over the 59 symbols\\
Revised channel & slack $\Delta$ on $\hat T$, initialised at 0, clipped at $10^{-6}$ and row-normalised; Adam, learning rate $10^{-4}$; no penalty\\
Generalised cross-entropy & $q=0.7$ on $p=\exp(-\mathcal{L}_{\mathrm{CTC}}/|y|)$, after the 2,000-step warm-up\\
Injection & $r_s = 2\bar r u_s$, $\bar r\in\{0.1,0.2,0.3\}$, training labels only (Section~\ref{sec:injection})\\
Bootstrap & speakers of test\_unseen; 500 resamples (single systems), 1,000 (paired); texts for Table~\ref{tab:est}, 1,000 resamples\\
\bottomrule
\end{tabular}
\end{table}

\end{document}